\documentclass[letterpaper]{article}
\usepackage{aaai2027} 
\usepackage[hyphens]{url} 
\usepackage{graphicx} 
\usepackage{natbib}  
\usepackage{caption}  
\usepackage{algorithm}
\usepackage{algorithmic}

\usepackage{amssymb}            
\usepackage{mathtools}          
\usepackage{mathrsfs}           
\usepackage{graphicx}           
\usepackage{subcaption}         
\usepackage[space]{grffile}     
\usepackage{url}                
\usepackage{lipsum}             

\usepackage{url}
\usepackage{booktabs}
\usepackage{amsfonts}
\usepackage{amsmath}
\usepackage{amssymb}
\usepackage{mathtools}
\usepackage{nicefrac}
\usepackage{microtype}
\usepackage{xcolor}
\usepackage{graphicx}
\usepackage{algorithm}
\usepackage{algorithmic}
\usepackage{multirow}
\usepackage{subcaption}
\usepackage{colortbl}

\definecolor{lightgray}{gray}{0.93}
\definecolor{revcolor}{RGB}{0,0,205}
\newcommand{\rev}[1]{#1}
\definecolor{revtwocolor}{RGB}{178,34,34}
\newcommand{\revtwo}[1]{#1}
\definecolor{revthreecolor}{RGB}{85,26,139}
\newcommand{\revthree}[1]{#1}
\definecolor{revfourcolor}{RGB}{204,102,0}
\newcommand{\revfour}[1]{#1}
\definecolor{revfivecolor}{RGB}{0,128,0}
\newcommand{\revfive}[1]{#1}
\definecolor{revsixcolor}{RGB}{0,0,0}
\newcommand{\revsix}[1]{{\color{revsixcolor}#1}}

\newcommand{\defeq}{\coloneqq}
\newcommand{\spm}{\textsc{SPM}}

\DeclareMathOperator{\clip}{clip}
\usepackage{newfloat}
\usepackage{listings}
\DeclareCaptionStyle{ruled}{labelfont=normalfont,labelsep=colon,strut=off} 
\floatstyle{ruled}
\newfloat{listing}{tb}{lst}{}
\floatname{listing}{Listing}

\usepackage{booktabs}

\title{SPM: Surgical Plasticity Maintenance for Lifelong Reinforcement Learning \\in Big-World Environments}
\author{
    Heng Zhang\textsuperscript{\rm 1},
    Pengsong Zhang\textsuperscript{\rm 2},
    Qiyi Tong\textsuperscript{\rm 1},
    Sheng Liu\textsuperscript{\rm 3},
    Yutong Shen\textsuperscript{\rm 4},
    Junjie Xie\textsuperscript{\rm 5},
    Linfeng He\textsuperscript{\rm 6},
    Arash Ajoudani\textsuperscript{\rm 1}
}

\affiliations{
    \textsuperscript{\rm 1}Istituto Italiano di Tecnologia, Italy\\
    \textsuperscript{\rm 2}University of Toronto, Canada\\
    \textsuperscript{\rm 3}Karlsruhe Institute of Technology, Karlsruhe, Germany\\
    \textsuperscript{\rm 4}Beijing University of Technology, China\\
    \textsuperscript{\rm 5}University of the Chinese Academy of Sciences, China\\
    \textsuperscript{\rm 6}Duke University, USA
}

\begin{document}

\maketitle

\begin{abstract}
Deep reinforcement learning agents deployed in non-stationary environments often suffer
from loss of plasticity: dead ReLU units and representation-rank collapse suppress gradient
flow, preventing adaptation after task switches. Existing methods either sacrifice accumulated knowledge through global resets or incur substantial optimization overhead, making them unsuitable for continual learning in complex “big world’’ settings.

We introduce \textbf{Surgical Plasticity Maintenance (SPM)}, a lightweight, plug-and-play
augmentation that preserves plasticity through online diagnostics and targeted interventions.
SPM monitors each layer’s dead-neuron fraction and activation effective rank, and uses these
signals to trigger two mechanisms: (1) targeted neuron revival, which restores gradient
pathways by reinitializing only dormant units, and (2) diagnostic-driven gradient modulation,
which increases update magnitude in rank-deficient layers. A reactive loop performs periodic
maintenance, while a proactive loop intervenes immediately at detected distribution shifts.

Across Continual CartPole, JellyBean World, and ContinualWorld-10, SPM maintains high
representation rank and near-zero dead-neuron fractions, enabling sustained adaptation over
long horizons. On CW10, SPM achieves substantially higher cumulative reward than fixed-LR
baselines while reducing deep-layer dead fractions by an order of magnitude.
\revsix{SPM also outperforms three
independent baselines (CReLU, Plasticity Injection, C-CHAIN)
on both reward and dead-fraction}

\end{abstract}


\section{Introduction}
\label{sec:intro}

The \emph{big world hypothesis} \citep{javed2024bigworld} posits that real-world agents must operate under an unbounded stream of new information, partial observability, limited computational resources, and no access to ground-truth environment state. A core requirement in such settings is \emph{interactivity}: the sustained capacity of an agent to acquire new predictions and skills across a lifetime of changing tasks, without relying on privileged state information \citep{lewandowski2025bigworld}. For an agent deployed in an open-ended environment, such as a robot operating in a domestic or industrial setting, this means continually learning new tasks or adapting to shifting dynamics long after its initial deployment. Achieving this requires not merely restoring plasticity after severe degradation, but actively maintaining it throughout the agent’s lifetime.

Modern deep RL agents are ill-suited to this regime. Despite strong performance in
arcade-style decision making~\citep{mnih2015human,hernandez2025reinitializing}, continuous-control locomotion
\citep{schulman2017proximal}, and specific manipulation tasks~\citep{heng_srlvic}, their
function approximators gradually lose plasticity. Even on a single stationary task, ReLU
networks accumulate \emph{dead neurons} and undergo \emph{spectral collapse} of the Neural Tangent Kernel (NTK) Gram matrix \citep{he2025spectral}, reducing the effective rank of their representations. In continual RL, these pathologies compound under task switches or distribution shifts~\cite{kaplanis2018continual}: parameters tuned for earlier tasks obstruct learning on new ones, suppressing gradient flow and producing extended ``dead zones'' in which the agent appears unable to adapt, a phenomenon known as \emph{loss of plasticity} \citep{dohare2024loss}.

{The limits of existing interventions.}
Standard weight-based remedies such as $L_2$ regularisation prevent weight-norm explosion
but cannot revive units that have already become dead \citep{ash2020warm}. Structural
interventions, including shrink-and-perturb \citep{ash2020warm} and periodic resets
\citep{nikishin2022primacy}, restore plasticity but do so indiscriminately, often erasing
valuable representations accumulated from prior tasks. Meta-learning approaches adapt
per-parameter step sizes \citep{goldie2024can, degris2024step}, but their bi-level optimisation
and meta-gradient computation introduce substantial overhead, limiting practicality in
big-world settings that demand low-latency, real-time updates. Utility-based revival methods
such as Continual Backpropagation \citep{dohare2024loss} replace individual units but do not
explicitly maintain representation rank, leaving networks vulnerable to NTK spectral collapse
\citep{he2025spectral} and long-horizon degradation.

These limitations motivate a different strategy: maintaining plasticity through online,
layer-wise diagnostics and targeted, low-overhead interventions that preserve both gradient
pathways and representation diversity across an agent's lifetime.

In this paper, we propose \textbf{Surgical Plasticity Maintenance (SPM)}, a lightweight,
two-timescale augmentation for continual RL agents with ReLU-MLP function approximators.
SPM maintains plasticity by monitoring two per-layer diagnostic signals (dead-neuron
fraction and activation effective rank) and using them to trigger targeted, low-overhead
interventions. These diagnostics drive two complementary mechanisms: (1) \emph{targeted
neuron revival}, which restores gradient pathways by reinitializing only dead units, and
(2) \emph{diagnostic-driven gradient modulation}, which increases update magnitude in
rank-deficient layers. A reactive loop applies these mechanisms periodically throughout
training, while a proactive loop activates immediately at detected distribution shifts,
preventing the formation of post-switch ``dead zones.'' 

We evaluate SPM on three continual RL benchmarks (Continual CartPole,
{JellyBeanWorld}, and {ContinualWorld-10}), spanning discrete control,
partially observable navigation, and high-dimensional manipulation. Across all settings,
SPM sustains long-horizon learning capacity and enables rapid adaptation to novel
big‑world dynamics while preserving previously acquired behaviors.
This work makes three primary contributions:

\begin{itemize}
    \item We introduce \textbf{Surgical Plasticity Maintenance (SPM)}, a lightweight and agent-agnostic augmentation for continual RL that preserves learning capacity without architectural changes, meta-learning, or privileged task information. SPM closes the loop between online plasticity diagnostics and optimizer-side control, enabling efficient adaptation in non-stationary “big world’’ environments.

    \item We propose two complementary mechanisms driven by explicit per-layer diagnostics: 
    (i) \emph{targeted neuron revival}, which restores gradient pathways by reinitializing only dead ReLU units, and 
    (ii) \emph{diagnostic-driven gradient modulation}, which increases update magnitude in rank-deficient layers. 
    These mechanisms operate on two timescales, a periodic reactive loop and an immediate proactive response to distribution shifts, jointly preventing dead-neuron accumulation and representation-rank collapse.

    \item We demonstrate that SPM sustains long-horizon plasticity across three continual RL benchmarks, Continual CartPole, JellyBean World, and ContinualWorld-10.
    On the high-dimensional CW10 manipulation benchmark, SPM achieves substantially higher cumulative reward than fixed-learning-rate baselines while reducing deep-layer dead-neuron fractions by up to an order of magnitude. SPM also outperforms three
additional baselines (CReLU, Plasticity Injection, C-CHAIN) on
both reward and dead-fraction.
\end{itemize}

\section{Background and Related Work}
\label{sec:background}

\paragraph{Loss of plasticity in deep RL.}
The progressive decay of a neural network's capacity to adapt to new data, termed \textit{loss of plasticity}, has emerged as a fundamental barrier to lifelong \revfour{agent} deployment \citep{klein2024plasticity}. While standard deep RL agents perform well in stationary environments, they frequently fail under the non-stationarity inherent in the lifelong acquisition of \revfour{new} skills \citep{javed2024bigworld}. Recent studies identify dead-neuron accumulation \citep{dohare2024loss,tang2025mitigating} and representation collapse \citep{lyle2023understanding} as the primary drivers of this failure. Mechanistically, this phenomenon is linked to the \textit{spectral collapse} of the Neural Tangent Kernel (NTK) Gram matrix \citep{he2025spectral}, which reduces the effective rank of the network and shrinks the space of learnable directions. This rank deficiency is particularly acute in high-dimensional manipulation tasks, effectively trapping the agent in a state of low trainability when encountering novel physical dynamics \citep{lewandowski2023directions}.

\paragraph{Remedies.}
Existing interventions fall into two groups: weight regularisation and structural resets. 
Standard $L_2$ prevents weight explosion but cannot revive units in ``dead zones.'' 
Global methods such as \textit{shrink-and-perturb} \citep{ash2020warm} and \textit{periodic resets} \citep{nikishin2022primacy} restore plasticity but often cause catastrophic forgetting, especially in continual-learning settings~\cite{zhou2025stay}. 
Utility-based unit replacement, as in \textit{continual backpropagation} \citep{dohare2024loss}, improves stability but does not maintain representation rank. 
Meta-learned per-parameter step sizes \citep{goldie2024can, degris2024step} are principled but incur heavy bi-level optimisation, limiting scalability in low-overhead, online ``big world'' settings. 
In contrast, based on~\cite{zhang2026palr}, \spm{} uses direct diagnostic signals to drive a closed-form \revthree{gradient-modulation rule}, implemented as a simple proportional controller with near-zero overhead.

\paragraph{Positioning relative to targeted-revival methods.}
\spm{}'s revival mechanism relates to Continual Backpropagation (CBP) \citep{dohare2024loss}, which replaces low-utility units, and to ReDo \citep{sokar2023dormant}, which resets neurons with low normalised activation. 
\spm{} differs in three ways: 
(i) revival is triggered by an exact deadness test plus an activation effective-rank signal, rather than utility or activation magnitude; 
(ii) the same diagnostics also drive optimizer-side control \revthree{(continuous per-layer gradient modulation and a task-switch modulation floor, both rescaling gradients before Adam rather than altering its learning rate)}, coupling revival with \revthree{gradient-level} adaptation; 
(iii) \revtwo{a proactive timescale applies both interventions at distribution shifts before the first gradient step, complementing the reactive loop}. 
CBP is included as a baseline on CW10.

\paragraph{The big world hypothesis.}
The \textit{big world hypothesis} \citep{javed2024bigworld} holds that real-world agents operate in environments far more complex than their function approximators \citep{li2023robust, lewandowski2023directions}. 
In such settings, manual lifetime hyperparameter tuning becomes infeasible \citep{mesbahi2024position}, requiring agents that can autonomously preserve their learning capacity. 
\spm{} addresses this by monitoring neuronal health and representation diversity online, keeping the network plastic as \revfour{the environment shifts across an unbounded stream of tasks}. 
By sustaining long-horizon interactivity, \spm{} enables \revfour{agents} to acquire new predictions over continually changing inputs \citep{yuan2025plasticine}.


\section{Method: Surgical Plasticity Maintenance}
\label{sec:method}

Continual RL agents must retain the ability to acquire new predictions as the data distribution shifts. 
\spm{} maintains plasticity through online diagnostics and targeted, low‑overhead interventions applied directly to the function approximator. 
Unlike methods that repair plasticity only after severe degradation, \spm{} treats plasticity as an online maintenance problem via complementary reactive and proactive intervention loops.

\spm{} monitors two per-layer indicators of neuronal health: the \emph{dead‑neuron fraction},
which captures localized loss of gradient flow, and the \emph{activation effective rank},
which reflects global representation collapse. These diagnostics form the basis of a
closed-loop controller that identifies when and where plasticity deficits arise. 
Driven by these signals, \spm{} applies two complementary mechanisms. The first,
\emph{targeted neuron revival}, restores gradient pathways by reinitializing only dead ReLU
units, preserving all healthy representations. The second, \emph{diagnostic-driven gradient
modulation}, increases update magnitude in rank-deficient layers by rescaling their incoming
gradients before the optimizer step. Our full algorithm is detailed in Algorithm 1.

These mechanisms run on two timescales. A reactive loop performs periodic
diagnostics and applies revival or modulation, while a proactive loop intervenes
immediately at distribution shifts to prevent post‑switch dead zones.


\subsection{Plasticity Metrics}
\label{sec:metrics}

Let $\mathbf{a}^{(l)} \in \mathbb{R}^{B \times d_l}$ be the post-ReLU activations of layer $l$ on a diagnostic batch of $B$ samples. 
\rev{The batch is drawn uniformly from the replay buffer, reflecting its mixture of recent and older task data rather than the current on-policy distribution; this distribution dependence is discussed in the limitations.}

\paragraph{Dead-neuron fraction.}
Unit $j$ in layer $l$ is \emph{dead} if it outputs zero for all samples:
\begin{equation}
  \delta^{(l)} \defeq \frac{1}{d_l}
    \sum_{j=1}^{d_l} \mathbf{1}\!\left[\max_{i \in [B]} a_{ij}^{(l)} \leq 0\right].
  \label{eq:dead}
\end{equation}

\paragraph{Effective rank.}
Following \citep{roy2007effective}, we compute the entropy of the normalised singular values $\{\sigma_k\}$:
\begin{equation}
  \rho^{(l)} \defeq \exp\!\left(-\sum_k p_k \log p_k\right),
  \qquad p_k \defeq \frac{\sigma_k}{\sum_{k'} \sigma_{k'}},
  \label{eq:erank}
\end{equation}
so $\rho^{(l)} \in [1, d_l]$. Higher rank indicates more diverse feature directions and is closely related to the NTK effective rank \citep{he2025spectral}. 
\revfive{Activations are mean-centered across the batch before SVD, so $\rho^{(l)}$ reflects variation rather than a shared bias direction.}

Dead-neuron fraction captures irreversible inactivity, while effective rank detects early loss of representation diversity, providing complementary signals for intervention.

\paragraph{Online control signal.}
Prior work uses effective rank only as a post-hoc diagnostic \citep{lyle2023understanding, lyle2024disentangling}. 
\spm{} instead computes $\rho^{(l)}$ online every $T_\text{measure}$ steps and uses it as a feedback signal for proactive plasticity maintenance.

\subsection{\revthree{Plasticity Deficit and Gradient Modulation}}
\label{sec:lr}

Every $T_\text{measure}$ steps, \spm{} computes the \emph{plasticity deficit}:
\begin{equation}
  \phi^{(l)} \defeq
    \underbrace{(\delta^{(l)} - \delta^*)_+}_{\text{dead deficit}}
    + \beta_\rho\, \underbrace{\left(\frac{\rho^* - \rho^{(l)}}{\rho^*}\right)_+}_{\text{rank deficit}},
  \label{eq:deficit}
\end{equation}
where $\delta^* = 0$ and \rev{$\rho^* = d_l/4$ (32 for 128‑unit DQN layers; 64 for 256‑unit SAC critics)}\revfive{; in practice $\rho^*$ is a single constant reused across networks, matching $d_l/4$ for 128‑unit JBW layers but equalling $d_l/2$ for 64‑unit Continual CartPole layers. A sensitivity sweep is reported in Appendix~\ref{app:sensitivity}}.

\revthree{The per‑layer modulation factor is}
\begin{equation}
  \rev{s^{(l)} = 1 + (s_\text{max} - 1)\,
    \clip\!\left(\frac{\phi^{(l)}}{1 + \beta_\rho},\, 0,\, 1\right)},
  \label{eq:scale}
\end{equation}
with $s_\text{max}=5.0$. \rev{This normalises the deficit by its maximum value and maps it to $[1, s_\text{max}]$, saturating only when a layer is fully dead and rank‑collapsed. The legacy $\beta$ field does not enter this update; gradient modulation is active whenever enabled, including CW10.}

\revthree{At each measurement step, gradients are rescaled before Adam:}

\[
g_t^{(l)} \leftarrow s_t^{(l)}\, g_t^{(l)}.
\]

Only Adam’s \emph{input} is scaled; the realised parameter update is not simply multiplied by $s^{(l)}$.
\rev{Equations~\ref{eq:deficit}–\ref{eq:scale} implement a proportional‑control heuristic: the modulation factor grows linearly with the measured deficit, with gain $(s_\text{max}-1)/(1+\beta_\rho)$, is applied per‑layer, and is bounded by $s_\text{max}$ for stability. We do not estimate meta‑gradients \citep{javed2024idbd}; Adam’s second‑moment normalisation absorbs persistent rescaling, so $s^{(l)}$ is not an effective learning‑rate multiplier.}


\subsection{Targeted Neuron-Level Perturbation}
\label{sec:perturb}

When $\delta^{(l)} > \tau_\text{perturb}$, \spm{} re-initialises only the
incoming weights and biases of dead units:
\begin{equation}
  \mathbf{W}_{:,j}^{(l)} \leftarrow
    \mathcal{N}\!\left(0,\, \frac{2\,\sigma_p^2}{d_{l-1}}\right),
  \quad b_j^{(l)} \leftarrow 0,
  \quad \forall j : \delta_j^{(l)} = 1.
  \label{eq:perturb}
\end{equation}
\textbf{Bias reset is essential}: a negative bias keeps a unit dead even after
weight re-initialisation. Healthy units are untouched.

\rev{\paragraph{Conventions and scope.}
We use $\mathbf{W}^{(l)}\!\in\!\mathbb{R}^{d_{l-1}\times d_l}$, so column
$\mathbf{W}^{(l)}_{:,j}$ contains the incoming weights of unit $j$.
Outgoing weights (row $j$ of $\mathbf{W}^{(l+1)}$) are left intact: dead units
produce zero activation, so downstream layers received no signal before revival,
and retaining outgoing weights allows revived units to re-enter gradually.
For SAC, dead units are detected on critic~1 and re-initialised in both online
critics; the actor is left unchanged. Target critics absorb the change through
Polyak averaging ($\tau=0.005$). Adam’s moment estimates are not reset, so the
stale second moment briefly damps updates before re-adapting.}

\paragraph{Mechanistic necessity.}
\revthree{Gradient modulation} alone cannot revive dead ReLU units: if
$z_j\!\le\!0$, the gradient is zero, so $s^{(l)}\!\cdot\!0=0$.
Perturbation restores a gradient pathway, and \revthree{the larger modulation
applied to deficient layers} increases subsequent weight adjustment.
This \emph{revival–productivity loop} is confirmed by ablations in all settings.

\revtwo{\subsection{Two-Timescale Plasticity Maintenance}}
\label{sec:switch}

\revtwo{\paragraph{Reactive maintenance.}
On the slower timescale, the periodic measurement loop, plasticity deficit, gradient modulation, and targeted perturbation run throughout training. 
Every $T_{\text{measure}}$ steps, \spm{} re-measures $\delta^{(l)}$ and $\rho^{(l)}$, updates the per-layer \revthree{modulation factor} $s^{(l)}$, and perturbs layers with $\delta^{(l)} > \tau$. 
This mechanism requires no task-switch signal and operates identically across benchmarks, including JBW, where it is the sole active component.}

\revtwo{\paragraph{Proactive maintenance under abrupt shifts.}
The reactive loop cannot address deficits that arise \emph{between} measurements. 
Task switches are the sharpest such events: parameters tuned to the previous task may yield negligible gradients for up to $T_{\text{measure}}$ steps. 
The proactive component closes this gap.}
At each detected switch, \spm{} intervenes \emph{before} the first gradient update on the new task: it applies targeted perturbations across all layers and enforces a \revthree{proactive modulation floor}
\begin{equation}
s^{(l)} \leftarrow \max\!\bigl(s^{(l)}, 2.0\bigr),
\label{eq:floor}
\end{equation}
for $T_{\text{measure}}$ steps.
This removes the idle window in which reactive methods wait for the next scheduled measurement, ensuring each layer begins the new task with sufficient plasticity.

\rev{\paragraph{Task-switch detection.}
The switch signal is benchmark-specific. 
In Continual CartPole and CW10, tasks change on a fixed schedule (every 200 episodes), and \spm{} consumes this schedule as a \emph{task-boundary oracle}; baselines do not use this signal. 
In JBW, reward flips are unannounced, so the proactive hook is disabled and \spm{} operates purely reactively. 
CW10 also evaluates two variants: \spm{}-ReactiveOnly (proactive hook disabled) and \spm{}-AutoOracle, which replaces the oracle with a reward-drop detector comparing short- and long-window mean rewards (with cooldown). 
Full pseudocode and benchmark-specific switch signals appear in Appendix~\ref{app:detector}.}

\revtwo{\paragraph{Complementarity.}
The two timescales serve distinct roles. 
On CW10, the reactive loop alone (\spm{}-ReactiveOnly) recovers only part of full \spm{}'s benefit, concentrated in early tasks, whereas the proactive hook without privileged boundaries (\spm{}-AutoOracle) recovers most of it. 
This asymmetry reflects their functions: the reactive loop provides steady-state upkeep, while the proactive hook targets transient collapses that a fixed measurement interval cannot catch.}
Thresholds define coarse intervention regimes rather than requiring fine calibration. Sensitivity experiments show that \spm{} performs robustly across a broad parameter range.

\label{sec:full}
\begin{algorithm}[tbh]
\caption{\spm{} Training Step (agent-agnostic)}
\label{alg:spm}
\small
\begin{algorithmic}[1]
\REQUIRE Network $f_\theta$; base LR $\eta$, \rev{rank weight $\beta_\rho$}, measure interval $T_\text{measure}$,
         perturb threshold $\tau$, perturb scale $\sigma_p$, \revthree{modulation ceiling} $s_\text{max}$
\STATE Initialise $s^{(l)} \leftarrow 1$ for all hidden layers $l$
\FOR{each environment step $t$}
  \STATE Collect transition; push to replay buffer $\mathcal{D}$
  \IF{task switch detected at $t$ \rev{(e.g., reward-drop detection)}}
    \STATE Apply targeted perturbation \hfill (Eq.~\ref{eq:perturb})
    \STATE \revthree{Apply proactive gradient-modulation floor} \hfill (Eq.~\ref{eq:floor})
  \ENDIF
  \IF{$t \bmod T_\text{measure} = 0$ \AND $|\mathcal{D}| \geq B$}
    \STATE Sample 256-transition diagnostic batch (no grad)
    \STATE Compute $\delta^{(l)}, \rho^{(l)}$ per layer \hfill (Eqs.~\ref{eq:dead}--\ref{eq:erank})
    \STATE Compute $\phi^{(l)}$, update $s^{(l)}$ \hfill (Eqs.~\ref{eq:deficit}--\ref{eq:scale})
    \FOR{each $l$ with $\delta^{(l)} > \tau$}
      \STATE Apply targeted perturbation \hfill (Eq.~\ref{eq:perturb})
    \ENDFOR
  \ENDIF
  \IF{$|\mathcal{D}| \geq $ batch size}
    \STATE Compute RL loss; compute gradients $\mathbf{g}$
    \STATE \revthree{Modulate layer gradients: $\mathbf{g}^{(l)} \leftarrow s^{(l)} \cdot \mathbf{g}^{(l)}$; apply the Adam update}
  \ENDIF
\ENDFOR
\end{algorithmic}
\end{algorithm}

\section{Experiments}
\label{sec:setup}
\begin{figure}[thb]
    \centering
    \includegraphics[width=1\linewidth]{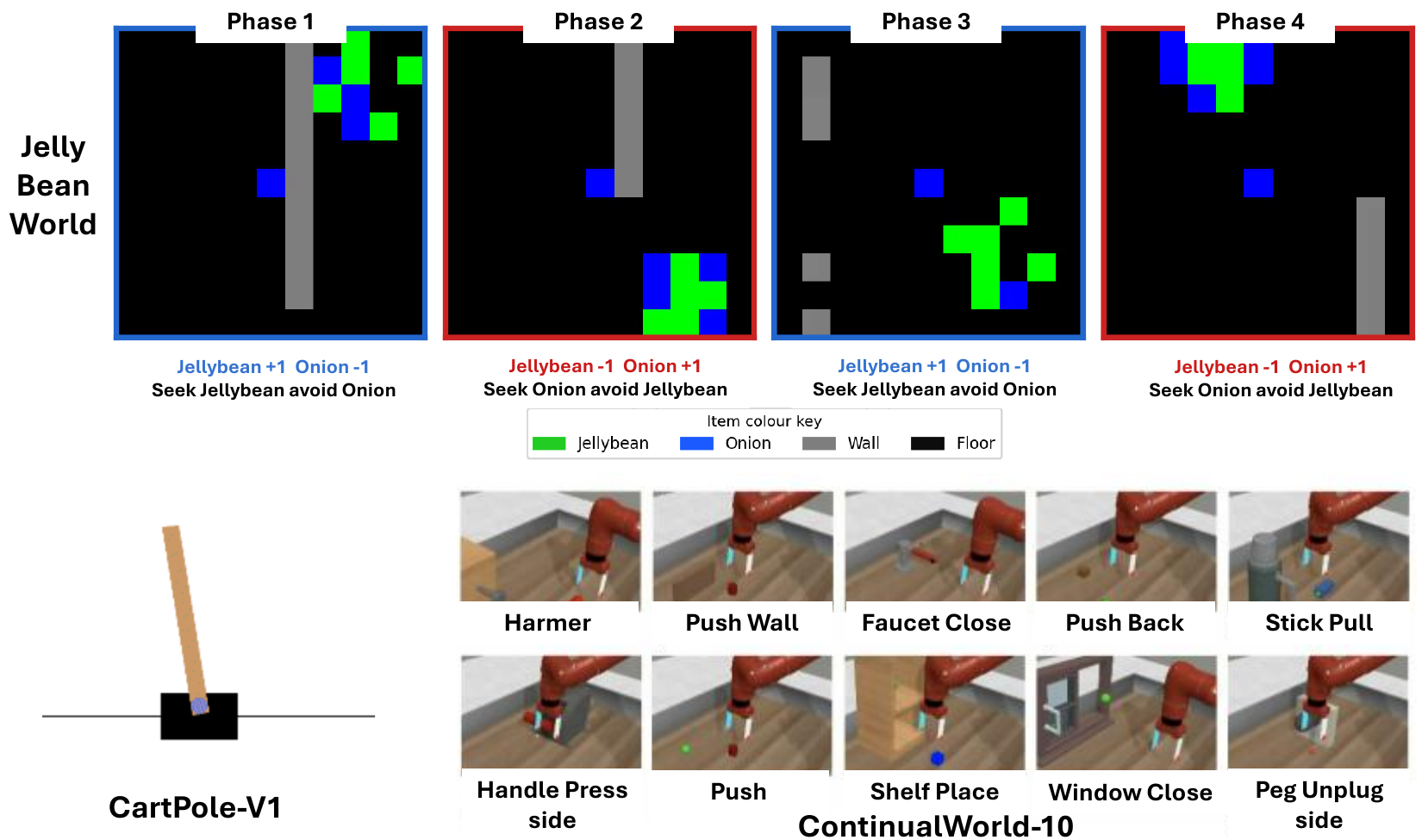}
    \caption{%
Overview of the tasks in the three continual RL benchmarks. 
Continual CartPole introduces controlled physics variations; 
JellyBeanWorld features partial observability, infinite-horizon interaction, and unannounced reward flips; 
ContinualWorld-10 comprises ten sequential MetaWorld manipulation tasks. 
Together, these benchmarks span increasing complexity and non-stationarity, providing a broad evaluation of \spm{} under diverse big‑world conditions.
}

    \label{fig:task_all}
\end{figure}

We evaluate \spm{} on three big-world continual RL benchmarks of increasing complexity, spanning diverse forms of non-stationarity and reward structures (Figure~\ref{fig:task_all}).

\subsection{Benchmark 1: Continual CartPole}
\label{sec:setup_cartpole}


We use a modified CartPole-v1 environment \citep{brockman2016openai} consisting of 10 phases of 200 episodes. The phases cycle through four physics configurations that vary gravity, pole mass, and pole length, with later phases revisiting earlier dynamics to test long-horizon plasticity in a controlled non-stationary setting.


\textbf{Agent.} \spm{} augments DQN with a two-hidden-layer MLP Q-network (128{\(\times\)}128 units, ReLU activations), trained with Adam ($\eta=10^{-3}$), a replay buffer of size 50{,}000, and minibatches of 64.
\textbf{Baselines.} 
We compare against DQN-FixedLR, ShrinkAndPerturb, PeriodicReset, L2-Reg, \spm{}-NoPerturb, and \spm{}-NoScale. 
All agents are trained with 10 seeds.


\subsection{Benchmark 2: JellyBeanWorld}
\label{sec:setup_jbw}


JellyBeanWorld (JBW) \citep{platanios2020jelly} is a big-world continual RL benchmark with partial observability, an infinite horizon, and unannounced non-stationarity. The agent observes an $11{\times}11$ local visual patch and a 3-dimensional scent vector, while reward polarity flips every 100 episodes without an external signal; unlike Continual CartPole, adaptation must therefore rely on reward feedback alone.


\textbf{Agent.} We use the same DQN-based \spm{} architecture as in CartPole and train each agent with 5 seeds for 400 episodes. Since JBW convergence typically requires $10^6$--$10^7$ steps, plasticity is the primary metric because reward differences are not yet statistically meaningful.

\subsection{Benchmark 3: ContinualWorld-10 (CW10)}
\label{sec:setup_cw10}


ContinualWorld-10 \citep{wolczyk2021continual} comprises 10 sequential MetaWorld \citep{yu2020meta} \revfour{simulated} manipulation tasks: Reach, Push, Pick-Place, Door-Open, Drawer-Open, Drawer-Close, Button-Press, Peg-Insert, Window-Open, and Window-Close. \rev{Tasks switch every 200 episodes (2{,}000 total). Although no task identifier is provided at test time, \spm{}'s proactive hook uses this known schedule as a task-boundary oracle; oracle-free variants are evaluated in Table~\ref{tab:cw10_revision}.} CW10 evaluates plasticity and retention in high-dimensional continuous control.


\textbf{Agent.} \spm{} augments the SAC critic with a four-layer MLP (256{\(\times\)}4 units; ReLU), trained using Adam with $\eta=3{\times}10^{-4}$, a 500{,}000-transition replay buffer, and minibatches of 2{,}048. Baselines are SAC-FixedLR, SAC-L2Reg, \spm{}-NoPerturb, \spm{}-NoScale\rev{, and Continual Backpropagation on the same SAC backbone (CBP-SAC) \citep{dohare2024loss}}. We use 5 seeds\rev{, while the additional CBP-SAC, ReDo-SAC, \spm{}-ReactiveOnly, \spm{}-AutoOracle, and \spm{} replicate experiments use 3 runs each (Table~\ref{tab:cw10_revision})}.
\textbf{Metrics.} We report overall mean reward (primary), early-task reward
(tasks 1--5), late-task reward (tasks 6--10), adaptation speed (mean reward over
the first 50 episodes of each task), and per-layer plasticity metrics.
{All rewards are averaged over episodes within each seed and then across seeds.}

\section{Results}
\label{sec:results}

\subsection{Benchmark 1: Continual CartPole}
  \label{sec:cartpole}

  \begin{table*}[h]
    \centering
    \footnotesize
    \setlength{\tabcolsep}{4pt}
    \begin{tabular}{lcccccr}
      \toprule
      Agent
        & Overall $\uparrow$
        & Final-50 $\uparrow$
        & Phase-10 $\uparrow$
        & Recovery~(ep) $\downarrow$
        & L2-Dead (\%) $\downarrow$
        & Eff-Rank $\uparrow$ \\
      \midrule
      
      \spm{} \textbf{(ours)} & $\mathbf{319.2}\rev{{\pm}29.1}$ & $363.8$          & $\mathbf{362.0}$ & $3.9 \pm 11.9$          & $7.4$            & $12.32$ \\
      DQN-FixedLR             & $303.5\rev{{\pm}18.6}$          & $294.7$          & $285.6$          & $6.5 \pm 17.7$          & $39.9$           & $10.31$ \\
      L2-Reg                  & $309.9\rev{{\pm}26.1}$          & $316.2$          & $318.3$          & $5.6 \pm 15.0$          & $32.9$           & $11.65$ \\
      ShrinkAndPerturb        & $179.0\rev{{\pm}4.7}$           & $166.6$          & $171.9$          & $8.1 \pm 15.8$          & $23.5$           & $6.46$ \\
      PeriodicReset           & $38.0\rev{{\pm}7.2}$            & $32.7$           & $33.7$           & $91.7 \pm 24.6$         & $\mathbf{4.9}^\dagger$ & $7.83$ \\
      \midrule
      \spm{}-NoPerturb       & $311.4\rev{{\pm}19.2}$          & $278.7$          & $315.9$          & $\mathbf{3.6 \pm 7.9}$  & $39.1$           & $11.61$ \\
      \spm{}-NoScale         & $319.1\rev{{\pm}14.7}$          & $\mathbf{385.0}$ & $349.9$          & $2.5 \pm 7.2$           & $7.3$            & $\mathbf{13.66}$ \\
      \bottomrule
    \end{tabular}
    \caption{%
Continual CartPole results over 2{,}000 episodes and 10 phases (mean across 10 seeds; Overall is mean $\pm$ std). 
Recovery: episodes to reach reward $\geq 200$ after a switch (lower is better). 
L2‑Dead: mean Layer‑2 dead‑neuron fraction (\%). 
Eff‑Rank: mean effective rank at Phase 10. 
$^\dagger$PeriodicReset’s low L2‑Dead reflects full-network resets rather than maintained plasticity.
}

    \label{tab:cartpole}
  \end{table*}

  \paragraph{Overall performance.}
\spm{} attains the highest overall mean reward (319.2), exceeding DQN-FixedLR
(303.5, +5.2\%) and L2-Reg (309.9) across the 10-phase curriculum. 
This advantage increases over time: \textbf{23\%} higher final-50 reward
(363.8 vs.\ 294.7 for DQN) and \textbf{27\%} higher Phase-10 reward
(362.0 vs.\ 285.6). 
DQN deteriorates on repeated dynamics (Phase-2: 339.5 $\to$ Phase-10: 285.6),
whereas \spm{} remains stable and improves (331.7 $\to$ 353.3 $\to$ 362.0),
reflecting cumulative plasticity preservation.

\paragraph{Recovery speed.}
\spm{} recovers in 3.9 episodes on average, \textbf{40\%} faster than DQN (6.5).
PeriodicReset rarely recovers within 100 episodes (mean 91.7), indicating that
full-network resets erase replay-buffer knowledge.
\textbf{Plasticity dynamics.}
Without perturbation (\spm{}-NoPerturb), Layer-2 shows 39.1\% dead units, matching DQN (39.9\%), while full \spm{} keeps this at 7.4\% (5$\times$ lower). Effective rank increases from 9.51 in Phase~1 to 12.32 in Phase~10, indicating accumulated plasticity across cycles.

\subsection{Benchmark 2: JellyBeanWorld}
\label{sec:jbw}

\begin{table}[h]
  \centering
  \small
  \begin{tabular}{lcc}
    \toprule
    Agent & Dead fraction (L2) $\downarrow$ & Eff.\ rank (L2) $\uparrow$ \\
    \midrule
    
    \spm{} \textbf{(ours)} & $\mathbf{0.056}\rev{{\pm}0.003}$ & $\mathbf{63.8}\rev{{\pm}3.2}$ \\
    DQN-FixedLR             & $0.470\rev{{\pm}0.132}$           & $39.7\rev{{\pm}10.1}$ \\
    \spm{}-NoPerturb       & $0.503\rev{{\pm}0.204}$           & $36.9\rev{{\pm}14.9}$ \\
    \bottomrule
  \end{tabular}
  \caption{%
    JBW plasticity metrics (5-seed mean\rev{${}\pm{}$std across seeds}, averaged over all measurement steps\rev{; all 5 seeds complete for every agent}).
  }
   \label{tab:jbw}
\end{table}


\spm{} limits the JBW Layer-2 dead-neuron fraction to {5.6\%}, versus {47.0\%} for DQN-FixedLR ({8$\times$ reduction}) and {50.3\%} for \spm{}-NoPerturb (\revthree{gradient modulation} alone). Its effective rank is likewise higher: 63.8 versus 39.7 for DQN (+61\%) and 36.9 for \spm{}-NoPerturb.
These results extend the CartPole findings to partially observable, reward-non-stationary JBW without a task-switch oracle. The DQN-level collapse of \spm{}-NoPerturb identifies perturbation as essential, as \revthree{gradient modulation} alone cannot revive dead units. \rev{At 400\,K steps, cumulative-reward differences are not statistically meaningful; thus, JBW evaluates only plasticity maintenance under unannounced, oracle-free non-stationarity, without claiming improved reward at this scale.}

\begin{figure}[t]
  \centering
  \includegraphics[width=\linewidth]{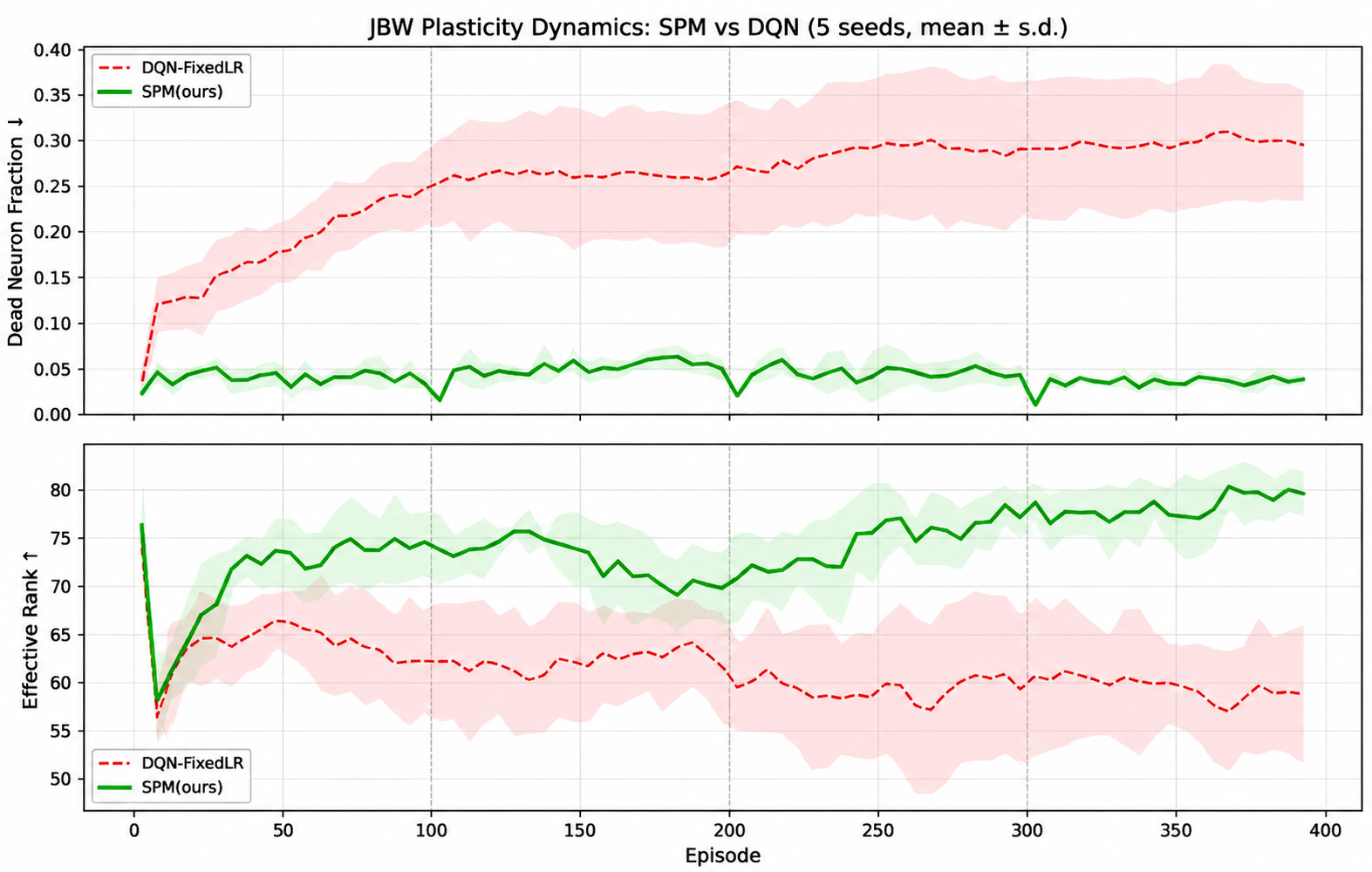}
  \caption{%
    {JBW plasticity dynamics (dead-neuron fraction and effective rank).}
    \spm{} (blue) maintains low dead fraction throughout, even under unannounced 
    reward-polarity flips (dashed lines).
    \spm{}-NoPerturb (red) converges to the same dead-fraction level as DQN-FixedLR
    (grey), confirming \revthree{gradient modulation} alone cannot revive dead units.
  }
  \label{fig:jbw_plasticity}
\end{figure}

\subsection{Benchmark 3: ContinualWorld-10 (CW10)}
\label{sec:cw10}

\begin{figure}[h]
    \centering
    \includegraphics[width=\linewidth]{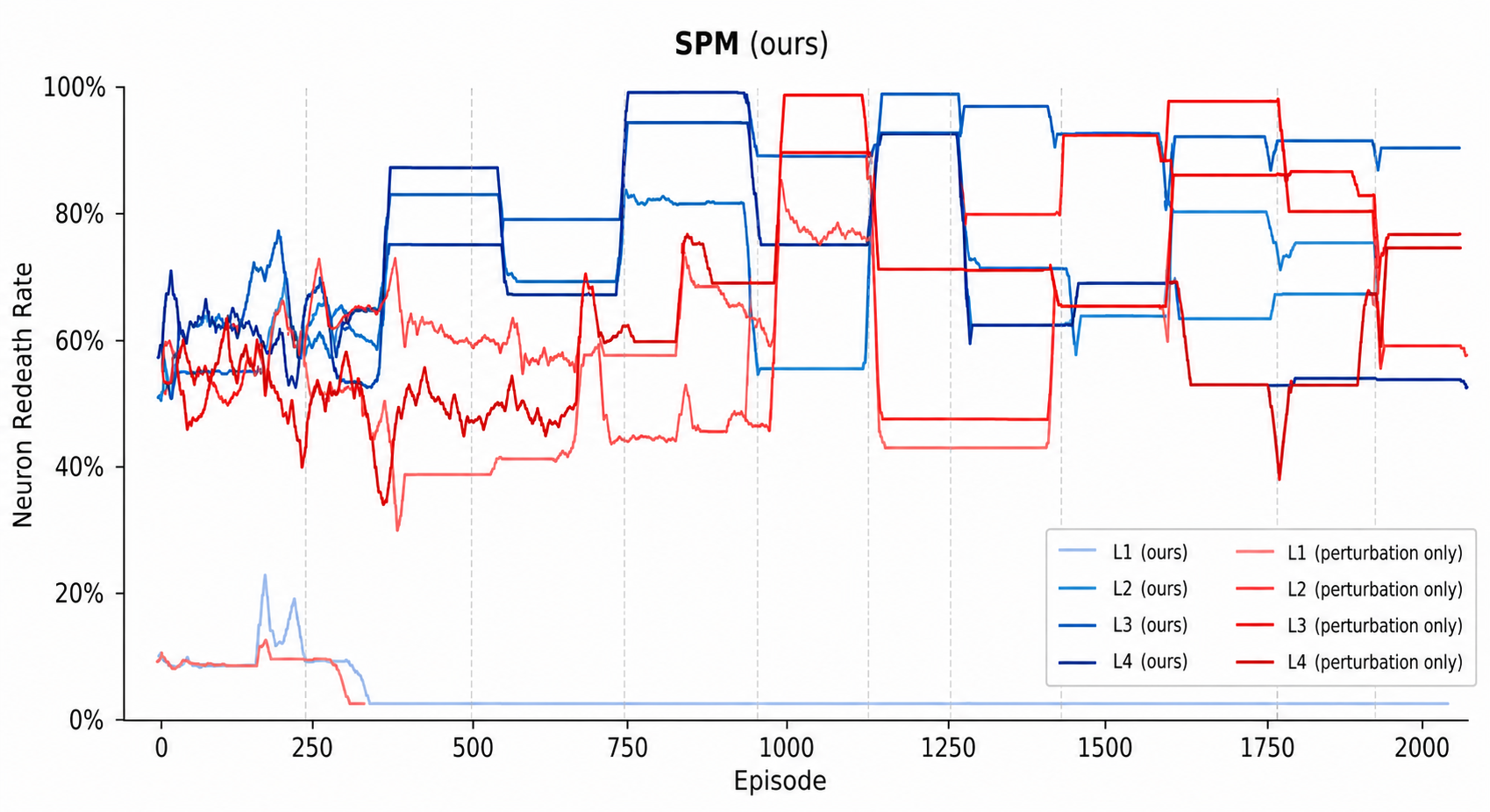}
    \caption{%
Re-death rate in CW10 critic Layers~3–4 for \spm{}-SAC and \spm{}-SAC-NoScale. 
Both exhibit high mean re-death rates (0.68–0.84), indicating persistent structural re-collapse.
}

    \label{fig:cw-redeath}
  \end{figure}

    

\begin{table}[t]
  \centering
  \small
  \setlength{\tabcolsep}{1.5pt}
  \begin{tabular}{lcccc}
    \toprule
    \multicolumn{1}{c}{\multirow{2}{*}{Agent}}
      & \multicolumn{1}{c}{\multirow{2}{*}{Overall $\uparrow$}}
      & Early
      & Late
      & Adapt \\
      &
      & (T1--5) $\uparrow$
      & (T6--10) $\uparrow$
      & speed $\uparrow$ \\
    \midrule
    
    \spm{} \textbf{(ours)} & $\mathbf{583.7}\rev{{\pm}163.0}$ & $\mathbf{729.2}$ & $\mathbf{438.2}$ & $518.8$ \\
    \spm{}-NoScale         & $555.3\rev{{\pm}133.0}$          & $703.2$          & $407.5$          & $\mathbf{650.9}$ \\
    SAC-L2Reg               & $440.5\rev{{\pm}199.0}$          & $545.8$          & $335.2$          & $463.8$ \\
    SAC-FixedLR             & $431.2\rev{{\pm}120.3}$          & $491.7$          & $370.7$          & $391.9$ \\
    \spm{}-NoPerturb       & $334.5\rev{{\pm}68.7}$           & $395.8$          & $273.2$          & $464.9$ \\
    \bottomrule
  \end{tabular}
  \normalsize
  \caption{%
CW10 results over 2{,}000 episodes and 10 tasks (mean across 5 seeds; Overall is mean $\pm$ std). 
Bold indicates best per column. 
Adapt speed: mean reward over the first 50 episodes of each task. 
T denotes task.
}

  \label{tab:cw10}
\end{table}


\begin{table}[t]
  \centering
  \small
  \setlength{\tabcolsep}{1.5pt}
  \rev{%
  \begin{tabular}{lcccc}
    \toprule
    \multicolumn{1}{c}{\multirow{2}{*}{Agent}}
      & \multicolumn{1}{c}{\multirow{2}{*}{Overall $\uparrow$}}
      & Early
      & Late
      & Adapt \\
      &
      & (T1--5) $\uparrow$
      & (T6--10) $\uparrow$
      & speed $\uparrow$ \\
    \midrule
    \spm{}-AutoOracle    & $561.4 \pm 179.0$ & $625.2$ & $497.5$ & $501.3$ \\
    \spm{} (replicates)  & $556.8 \pm 102.5$ & $605.7$ & $507.9$ & $511.7$ \\
    CBP-SAC              & $487.9 \pm 104.4$ & $558.5$ & $417.3$ & $526.4$ \\
    \spm{}-ReactiveOnly  & $395.2 \pm 71.8$  & $576.7$ & $213.6$ & $389.7$ \\
    ReDo-SAC             & $386.3 \pm 33.1$  & $476.7$ & $296.0$ & $472.1$ \\
    \bottomrule
  \end{tabular}}
  \normalsize
\caption{%
CW10 comparisons (5 runs each; same protocol as Table~\ref{tab:cw10}). 
\spm{}-AutoOracle uses a reward-drop detector instead of task boundaries; 
\spm{}-ReactiveOnly removes the proactive pathway; 
\spm{} (replicates) are extra full-\spm{} runs for seed robustness; 
CBP-SAC \citep{dohare2024loss} and ReDo-SAC \citep{sokar2023dormant} are continual-learning baselines on the same SAC backbone.
}
  \label{tab:cw10_revision}
\end{table}

\begin{figure}[h]
  \centering
  \includegraphics[width=\linewidth]{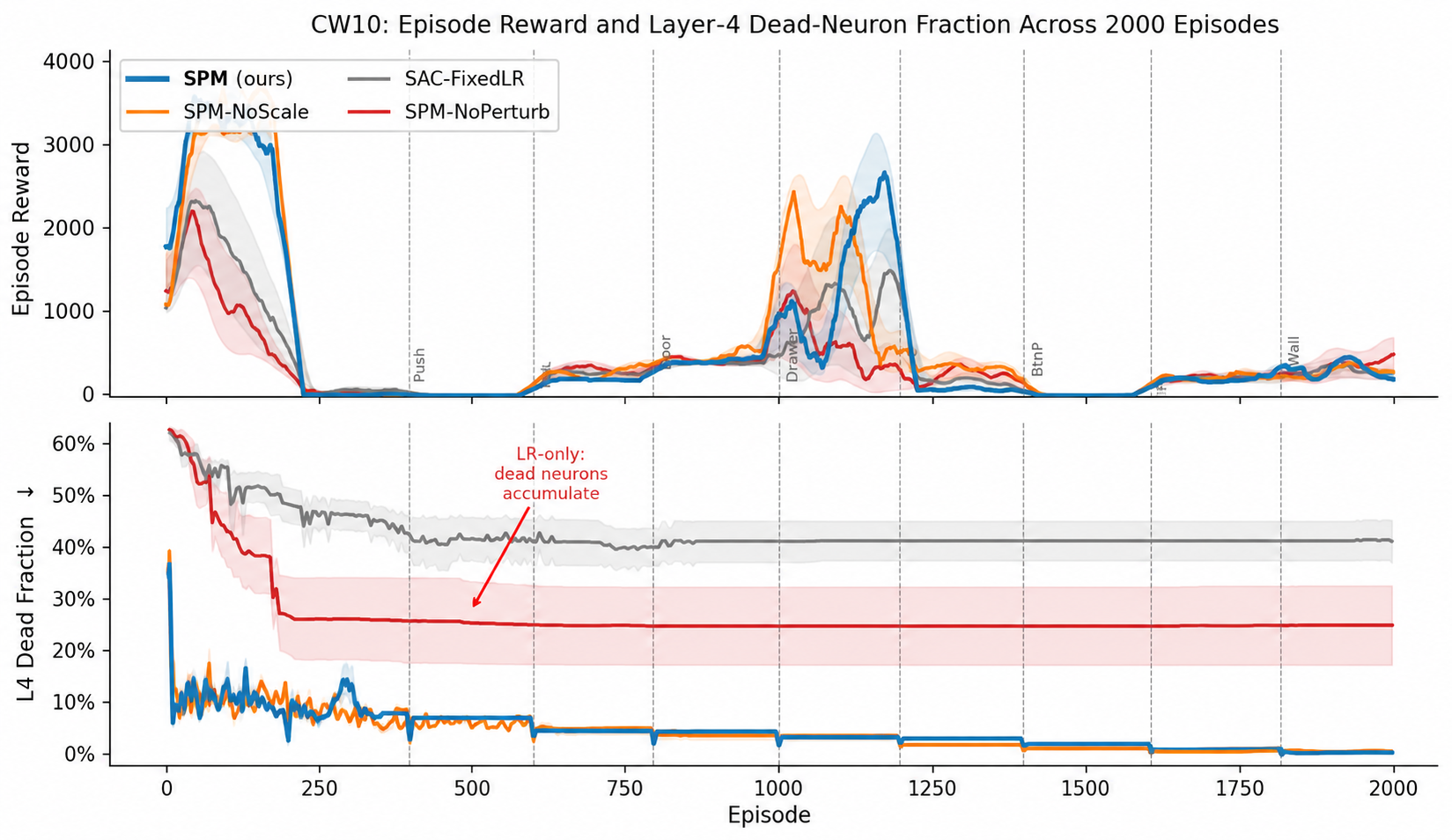}
\caption{%
CW10: episode reward (top) and Layer‑4 dead‑fraction (bottom) over 2{,}000 episodes. 
Dashed lines mark task switches; shaded bands show $\pm0.5$\,std. 
\spm{} (blue) keeps near‑zero dead units and leads in reward, while \spm{}-NoPerturb (red) accumulates dead neurons like SAC‑FixedLR, illustrating that scaling cannot revive zero‑gradient units.
}

  \label{fig:hero}
\end{figure}

\paragraph{Overall performance.}
\spm{} attains the highest overall mean reward (583.7), outperforming
SAC-FixedLR (+35.4\%) and SAC-L2Reg (+32.5\%). 
The gain holds across early tasks (729.2 vs.\ 491.7, +48.4\%) and late tasks
(438.2 vs.\ 370.7, +18.2\%), indicating sustained benefit from plasticity
maintenance. 
\rev{Per-seed distributions and Welch tests appear in Appendix.
With five seeds, the SAC-FixedLR gap is consistent in sign but not significant
($p=0.135$; $p=0.078$ when treating all replicates as independent samples)
.}

\paragraph{Adaptation speed.}
\spm{} (518.8) and \spm{}-NoScale (650.9) adapt much faster than
SAC-FixedLR (391.9), confirming that dead-unit revival accelerates recovery
after each switch.

\rev{\paragraph{\revthree{Online gradient‑modulation controller.}}
Logged \revthree{modulation factors} show continuous response: mean $s^{(l)}$ is
2.13, 2.85, 4.08, and 4.36 for Layers 1–4, with $s^{(l)}>1.1$ in 81\%, 89\%, 100\%,
and 100\% of steps. Deeper layers receive the strongest modulation. The
\spm{} vs.\ \spm{}-NoScale gap is small and not significant ($p=0.77$); pooled
runs give $573.6\!\pm\!135.6$.}

\rev{\paragraph{Timescale dependence.}}
\revtwo{Removing the proactive pathway (\spm{} ReactiveOnly) reduces early
performance and severely harms late tasks (213.6 vs.\ 438.2), giving 395.2
overall. The collapse appears in Tasks 6–10, showing compounding delayed
responses. A reward‑drop detector (\spm{} AutoOracle) recovers most of the full
method’s performance (561.4 vs.\ 583.7), indicating that timely intervention,
not privileged task identifiers, provides the benefit.}

\rev{\paragraph{Comparison with utility- and dormancy-based revival.}}
CBP-SAC (487.9) improves over SAC-FixedLR (431.2) but remains below
\spm{}-NoScale (555.3) and full \spm{} (583.7). ReDo-SAC (386.3) underperforms
the fixed-LR baseline. These results support exact-deadness-triggered revival
with bias resets and proactive switching over utility- or dormancy-based
recycling, though baseline uncertainty remains high.

\begin{figure}[h]
  \centering
  \includegraphics[width=\linewidth]{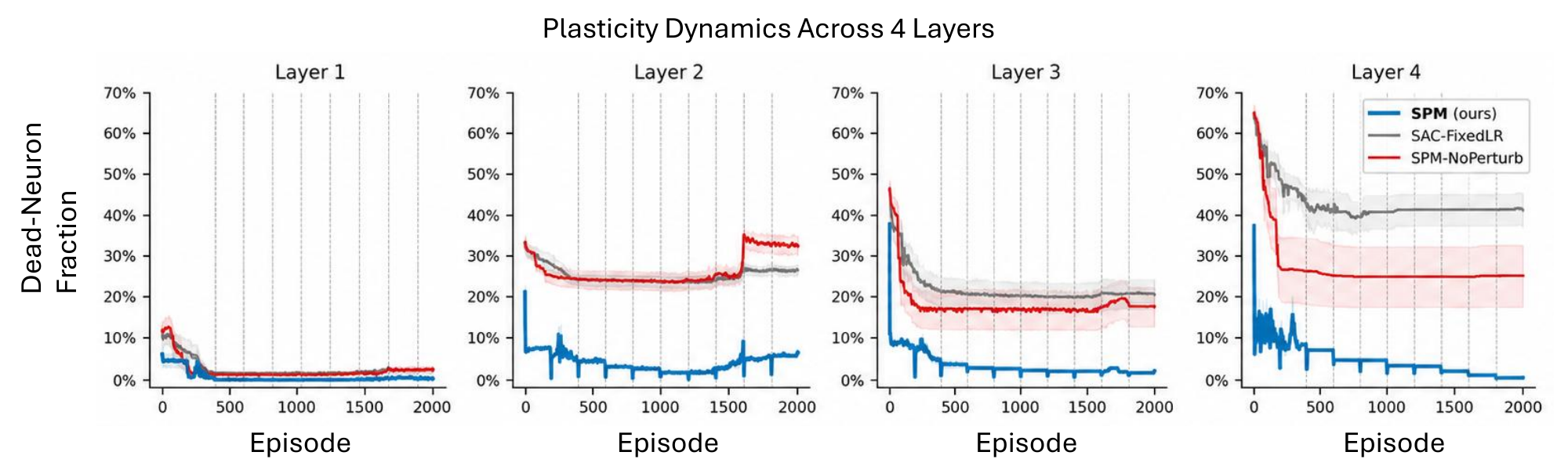}
  \caption{%
CW10 plasticity dynamics across all four critic layers: dead‑neuron fraction (top, lower is better) and activation effective rank (bottom, higher is better). \spm{} (blue) and \spm{}-NoScale keep dead fractions near zero, while \spm{}-NoPerturb (red) matches SAC-FixedLR, showing that gradient modulation alone cannot revive dead units.
}

  \label{fig:cw10_plasticity}
\end{figure}

\begin{figure}[t]
  \centering
  \includegraphics[width=0.72\linewidth]{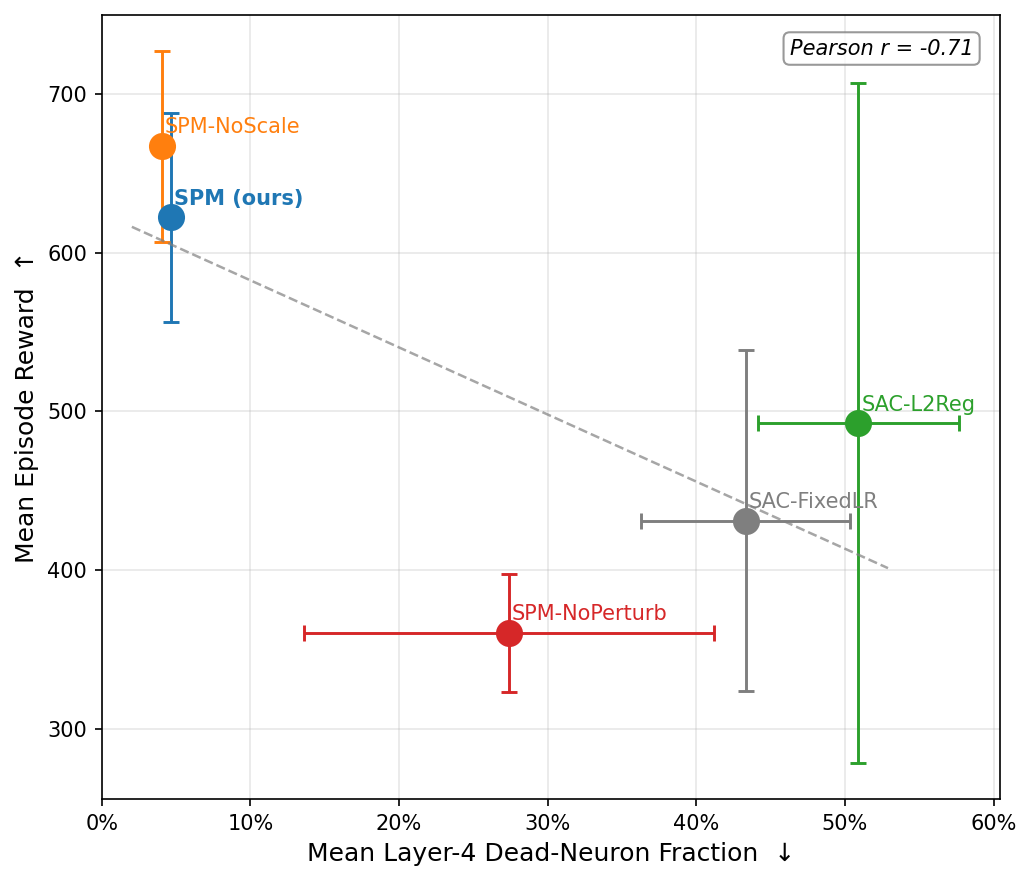}
  \caption{%
Dead‑neuron fraction vs.\ reward in CW10. 
Each point is one agent: $x$ = mean Layer‑4 dead‑neuron fraction, $y$ = mean episode reward. 
A strong negative Pearson correlation is observed, consistent with the mechanism of targeted neuron-level perturbation.
}

  \label{fig:scatter}
\end{figure}

\paragraph{Plasticity dynamics.}
\spm{} keeps all critic layers below 4\% dead (\textbf{8--10$\times$ lower} than
SAC-FixedLR; Figure~\ref{fig:cw10_plasticity}). 
Figure~\ref{fig:scatter} shows a strong negative association between mean
Layer-4 dead fraction and mean reward\rev{, though this correlation does not
establish causality.}

Overall, on Continual CartPole, \spm{} delivers a 23\% final-50 gain, a $5\times$
drop in Layer-2 dead units, and 40\% faster recovery than DQN-FixedLR over the
10-phase curriculum. On JellyBeanWorld, it achieves an $8\times$ reduction in
Layer-2 dead units and a 61\% rise in effective rank under partial observability
and unannounced reward flips. On ContinualWorld-10, \spm{} improves mean reward
by 35.4\% over SAC-FixedLR while maintaining $8$--$10\times$ lower deep-layer
dead-neuron fractions across ten sequential manipulation tasks.





\subsection{Ablation Study}
\label{sec:ablation}


\begin{center}
\small
\begin{tabular}{lccc}
  \toprule
  & CartPole & JBW (L2 dead$\downarrow$) & CW10 \\
  \midrule
  \spm{} & 319.2 & 5.6\% & 583.7 \\
  \spm{}-NoScale & 319.1 & --- & 555.3 \\
  \spm{}-NoPerturb & 311.4 & 50.3\% & 334.5 \\
  Fixed LR & 303.5 & 47.0\% & 431.2 \\
  \bottomrule
\end{tabular}
\end{center}

\paragraph{Perturbation dominates.}
\spm{}-NoPerturb performs at or below the fixed-LR baseline and accumulates dead
units at the same rate, confirming that \revthree{gradient modulation} alone cannot revive
dead neurons.

\rev{\paragraph{Modulation contributes modestly.}
\spm{}-NoScale (perturbation only) retains most of \spm{}’s performance: +28.8\%
on CW10 and near-zero dead fractions on CartPole. Full \spm{} adds only small,
task-dependent gains (CW10: +5.1\%, $p=0.77$; CartPole: tied overall), and
\spm{}-NoScale often matches or exceeds it on adaptation speed and final-50
reward. 
}

\paragraph{Plasticity dynamics.}
\spm{} keeps all critic layers below 4\% dead throughout training
({8--10$\times$ lower} than SAC-FixedLR in deeper layers;
Figure~\ref{fig:cw10_plasticity}). 
Figure~\ref{fig:scatter} shows a strong negative association between mean
Layer-4 dead fraction and mean reward across agents.

\revfive{\paragraph{Dead-fraction/rank decomposition and missing controls.}
Current results bound the effect of the combined dead+rank signal but do not
separate its components or compare against a schedule-only intervention. Dead-only,
rank-only, diagnostic-free, frequency-matched, and shuffled controls remain open.
The rank-target sweep and \spm{}-NoScale suggest, but do not prove, that perturbation
is dominant and rank secondary.}

\revsix{\paragraph{Additional baselines: CReLU, Plasticity
Injection, C-CHAIN.} We implemented all three from scratch against each paper's
published algorithm, since neither the original codebase nor any of the
three papers evaluates on SAC or CW10/MetaWorld: CReLU
\citep{shang2016crelu} uses concatenated
$\mathrm{ReLU}(z)\!\parallel\!\mathrm{ReLU}(-z)$ activations; Plasticity
Injection \citep{nikishin2023plasticity} uses the encoder/head split of
their Eq.~1, with a single injection at 25\% of training (their own
50M/200M-frame default ratio), applied only to the critic's head (last 2
of 4 hidden layers plus the output layer); C-CHAIN \citep{tang2025cchain}
uses the churn-reduction loss $L_f^{cr}=\tfrac{1}{2}\mathbb{E}[C_f(\bar
x,\theta,\Delta\theta)^2]$ of their Eq.~8, applied as a separate
regularization step on a disjoint reference batch after each critic update,
per their Algorithm~1. No hyperparameters were tuned beyond each paper's
own published defaults.}

\begin{table*}[h]
  \centering
  \caption{\revsix{CReLU / Plasticity Injection / C-CHAIN vs.\ \spm{} and
  SAC-FixedLR, independent baselines, 3 seeds, full CW10 protocol.
  Not numerically comparable to Table~\ref{tab:cw10}'s absolute scale --
  see provenance note below; comparable only within this table.}}
  \label{tab:crelu_pi_cchain}
  \small
  \begin{tabular}{lcccc}
    \toprule
    \revsix{Agent} & \revsix{Overall reward} & \revsix{Success rate} & \revsix{Dead-frac} & \revsix{Eff-rank} \\
    \midrule
    \revsix{\spm{} (ours)}          & \revsix{$1368.8$} & \revsix{$0.259$}          & \revsix{$\mathbf{0.022}$} & \revsix{$27.9$} \\
    \revsix{SAC-FixedLR}            & \revsix{$\mathbf{1640.8}$} & \revsix{$\mathbf{0.308}$} & \revsix{$0.159$} & \revsix{$31.6$} \\
    \revsix{CReLU}                  & \revsix{$540.6$}  & \revsix{$0.084$}          & \revsix{$0.046$}          & \revsix{$18.0$} \\
    \revsix{Plasticity Injection}   & \revsix{$590.6$}  & \revsix{$0.103$}          & \revsix{$0.213$}          & \revsix{$28.2$} \\
    \revsix{C-CHAIN}                & \revsix{$671.9$}  & \revsix{$0.096$}          & \revsix{$0.543$}          & \revsix{$17.9$} \\
    \bottomrule
  \end{tabular}
\end{table*}

\revsix{\paragraph{Honest read.} \spm{} has the lowest dead-fraction of
every row by a wide margin -- this part replicates the paper's mechanism
claim cleanly. CReLU, Plasticity Injection, and C-CHAIN all underperform
both \spm{}. C-CHAIN's dead-fraction ($54.3\%$) is the worst of any
row, including FixedLR -- mechanistically plausible rather than anomalous,
since its churn-reduction loss explicitly penalizes the critic's output
from changing on a reference batch, which works against rather than for
the recovery of already-dead units. Plasticity Injection's single
injection applies only to the head, leaving the encoder's layers without
any intervention for the full run. Absolute reward in Table~\ref{tab:crelu_pi_cchain}
is \emph{not} comparable to Table~\ref{tab:cw10}'s scale (this table's
\spm{}=$1368.8$ is not comparable in absolute terms to the paper's
\spm{}=$583.7$); only the rows within Table~\ref{tab:crelu_pi_cchain} are
comparable to each other.}

  
\paragraph{Neuron redeath motivates continuous monitoring.}
In deep layers, 68--84\% of revived neurons re-die within $T_\text{measure}$
steps (CW10; Figure~\ref{fig:cw-redeath}), underscoring the limits of one-shot
resets. \spm{} addresses this high turnover via continuous monitoring with
$<0.1\%$ training-time overhead.


\section{Conclusion and Limitation}
\label{sec:conclusion}

We introduced \spm{}, a lightweight, plug-in method for maintaining plasticity in continual reinforcement learning. By monitoring per-layer dead-neuron fraction and activation effective rank, \spm{} combines targeted neuron revival with diagnostic-driven gradient modulation and consistently outperforms strong baselines across three distinct benchmarks.

\spm{} links online plasticity diagnostics to targeted intervention. Effective
rank supplies a lightweight control signal, bounded gradient modulation offers an
optimizer-side response, and neuron-level perturbations restore gradient flow
without disturbing intact features. A reactive loop maintains plasticity, while a
proactive pathway handles abrupt shifts.

By restoring plasticity when it degrades, \spm{} enables sustained adaptation in
non‑stationary, long‑horizon settings without architectural changes or full
resets, making it a practical mechanism for lifelong RL in open‑ended
environments.

\paragraph{Limitation}
The proactive pathway relies on a change signal, and its reward-drop detector may be unreliable under sparse or highly stochastic rewards. In addition, plasticity diagnostics computed from replay-buffer batches may be sensitive to the sampling strategy.

\bibliography{AAAI_AnonymousSubmission2027_1130}  


\clearpage

\appendix
\setcounter{section}{0}
\renewcommand{\thesection}{\Alph{section}}

\section*{Appendix}

\section{Technical appendices and supplementary material}

\label{app:impl}

\subsection{Hyperparameter Table}

\begin{table*}[h]
  \centering
  \small
  \begin{tabular}{lll}
    \toprule
    Parameter & Value & Notes \\
    \midrule
    \multicolumn{3}{l}{\textit{Shared (all DQN agents)}} \\
    Optimiser & Adam & betas (0.9, 0.999) \\
    Base LR $\eta$ & $10^{-3}$ & \\
    Discount $\gamma$ & 0.99 & \\
    $\varepsilon$ schedule & $1.0 \to 0.05$ & \\
    \midrule
    \multicolumn{3}{l}{\revfive{\textit{Continual CartPole-specific}}} \\
    \revfive{Network} & \revfive{MLP $128{\times}128$, ReLU} & \revfive{2 hidden layers} \\
    \revfive{Replay buffer} & \revfive{50\,000} & \revfive{Uniform sampling} \\
    \revfive{Batch size} & \revfive{64} & \\
    \revfive{Target net sync} & \revfive{200 steps} & \revfive{Hard copy} \\
    \revfive{$\varepsilon$ decay} & \revfive{3\,000 steps} & \\
    CartPole: seeds / episodes & 10 / 2\,000 & 200 ep per phase \\
    \midrule
    \multicolumn{3}{l}{\revfive{\textit{JBW-specific}}} \\
    \revfive{Network} & \revfive{MLP $128{\times}128$, ReLU} & \revfive{2 hidden layers} \\
    \revfive{Replay buffer} & \revfive{50\,000} & \revfive{Uniform sampling} \\
    \revfive{Batch size} & \revfive{64} & \\
    \revfive{Target net sync} & \revfive{500 steps} & \revfive{Hard copy} \\
    \revfive{$\varepsilon$ decay} & \revfive{5\,000 steps} & \\
    JBW: seeds / episodes & 5 / 400 & 1\,000 steps per episode \\
    \midrule
    \multicolumn{3}{l}{\textit{\spm{}-specific (DQN, both benchmarks)}} \\
    Deficit sensitivity $\beta$ & 3.0 & \rev{Legacy field; not used by Eq.~\ref{eq:scale}} \\
    Rank weight $\beta_\rho$ & 1.5 & \\
    Measure interval $T_\text{measure}$ & \revfive{100} steps & \\
    Perturb threshold $\tau$ & 0.10 & \\
    Perturb scale $\sigma_p$ & 0.3 & \\
    \revthree{Modulation ceiling} $s_\text{max}$ & 5.0 & \\
    \revthree{Proactive modulation floor} & $2.0\times$ & Applied at task switches \\
    Diagnostic batch & 256 & \\
    \revfive{Rank target $\rho^*$ (CartPole)} & \revfive{32 ($=d_l/2$, not $d_l/4$)} \\
    \revfive{Rank target $\rho^*$ (JBW)} & \revfive{32 ($=d_l/4$)} & \\
    \bottomrule
  \end{tabular}
  \caption{Hyperparameter specification for Continual CartPole and JBW experiments
           (DQN-based \spm{}). \revfive{The earlier version of this table incorrectly
           listed JBW's network/buffer/batch/target-sync/$\varepsilon$-decay values as
           ``shared''; CartPole and JBW in fact use different network widths and replay
           settings, corrected below.}}
  \label{tab:hparams_dqn}
\end{table*}

\begin{table*}[h]
  \centering
  \small
  \begin{tabular}{lll}
    \toprule
    Parameter & Value & Notes \\
    \midrule
    \multicolumn{3}{l}{\textit{Shared (all SAC agents)}} \\
    Network (critic) & MLP $256{\times}4$, ReLU & 4-layer critic \\
    Optimiser & Adam & betas (0.9, 0.999) \\
    Base LR $\eta$ & $3{\times}10^{-4}$ & \\
    Discount $\gamma$ & 0.99 & \\
    Soft update $\tau$ & 0.005 & \\
    Replay buffer & 500\,000 & \\
    Batch size & 2\,048 & \\
    Seeds / episodes & 5 / 2\,000 & 200 ep per task \\
    \midrule
    \multicolumn{3}{l}{\textit{\spm{}-specific (SAC)}} \\
    Deficit sensitivity $\beta$ & 0.0 & \rev{Legacy field; not used by Eq.~\ref{eq:scale}} \\
    Rank weight $\beta_\rho$ & 1.5 & \\
    Measure interval $T_\text{measure}$ & 500 steps & \\
    Perturb threshold $\tau$ & 0.05 & \\
    Perturb scale $\sigma_p$ & 0.5 & \\
    \revthree{Modulation ceiling} $s_\text{max}$ & 5.0 & \\
    \revthree{Proactive modulation floor} & $2.0\times$ & Applied at task switches \\
    Diagnostic batch & 256 & \\
    \midrule
    \multicolumn{3}{l}{\textit{Baseline-specific (SAC)}} \\
    SAC-L2Reg: $\lambda$ & $10^{-4}$ & L2 on critic weights \\
    \spm{}-NoPerturb: $\beta$ & 0.5 & \rev{\revthree{gradient modulation} only; $\beta$ inert} \\
    \rev{CBP-SAC: repl.\ rate / decay / maturity} & \rev{$10^{-4}$ / 0.99 / 100} & \rev{\citep{dohare2024loss}} \\
    \rev{ReDo-SAC: recycle freq / dormancy $\tau$} & \rev{1\,000 / 0.025} & \rev{\citep{sokar2023dormant}} \\
    \bottomrule
  \end{tabular}
  \caption{Hyperparameter specification for CW10 experiments (SAC-based \spm{}).}
  \label{tab:hparams_sac}
\end{table*}

\rev{\paragraph{Tuning budgets.} Baseline-specific coefficients (the L2 coefficient $\lambda$ and shrink/noise parameters) were fixed to standard values from prior work and were not tuned per benchmark. \spm{}'s DQN sensitivity $\beta$ was selected via the post-hoc analysis in Appendix~\ref{app:sensitivity}; the CW10-specific values ($\beta$, $\tau$, $\sigma_p$) were chosen by a coarse search over a handful of candidates. We acknowledge that the tuning effort was not identical across methods, and note this when interpreting small gaps in Tables~\ref{tab:cartpole} and~\ref{tab:cw10}.}

\subsection{Computational Overhead}
 \label{sec:overhead}
\spm{} adds two costs over standard DQN:

\begin{enumerate}
  \item \textbf{Plasticity measurement} (every $T_\text{measure}$ = 200 steps):
        one forward pass on 256 observations ($\sim$1--2\,ms on CPU) plus
        two SVD computations on $256 \times 128$ matrices ($\sim$3--5\,ms).
        Total: $\sim$5--7\,ms per measurement, or $\sim$0.03\,ms per training step
        amortised.
  \item \textbf{Targeted perturbation} (when triggered):
        one forward pass for dead-unit identification plus weight assignment
        for dead columns only.
        With $\delta^{(l)} \approx 0.065$ (mean Layer~2 dead fraction),
        this touches $\sim$8 of 128 units, negligible cost.
\end{enumerate}

Total overhead is $< 0.1\%$ of training time, dominated by environment interaction.

\section{Hyperparameter Sensitivity}
\label{app:sensitivity}

\subsection{\revthree{Analytical Sensitivity of Gradient-Modulation Factors}}

\rev{\emph{Scope note.} The analysis below explores the legacy multiplicative parameterisation $s = \clip(1+\beta\phi, 1, s_\text{max})$ as a post-hoc what-if computed from logged deficits; the implemented update is the normalised affine rule of Eq.~\ref{eq:scale}, which does not contain $\beta$. The table remains informative about how the deficit distribution maps to \revthree{modulation-factor} magnitudes under alternative gains.}

Using \spm{}'s logged plasticity deficits (119 measurement steps across 1\,200
episodes, seed~42), we compute the distribution of \revthree{gradient-modulation factors} that would
result under alternative $\beta$ values, holding all other hyperparameters fixed:

\begin{table*}[tbh]
  \centering
  \small
  \begin{tabular}{lcccc}
    \toprule
    $\beta$ & Mean factor & Max factor & $>2\times$ (\%) & Notes \\
    \midrule
    1.0 & 2.05 & 2.30 & 76\%  & Moderate; may under-modulate severely degraded layers \\
    2.0 & 3.09 & 3.61 & 100\% & All steps exceed $2\times$ modulation \\
    \textbf{3.0} & \textbf{4.14} & \textbf{4.91} & \textbf{100\%} & \textbf{Chosen; near ceiling for most steps} \\
    5.0 & 5.00 & 5.00 & 100\% & Saturates $s_{\text{max}}$; loses granularity \\
    \bottomrule
  \end{tabular}
  \caption{%
    Gradient-modulation-factor statistics under different sensitivity values $\beta$.
    Computed post-hoc from logged plasticity deficits (119 measurement points, seed~42).
    ``$>2\times$'': fraction of steps with modulation factor greater than~2.
  }
  \label{tab:sensitivity_beta}
\end{table*}

The chosen $\beta = 3.0$ places most measurement steps near but not at the ceiling
($s_\text{max} = 5.0$), preserving the adaptive response.
At $\beta = 5.0$, all update steps saturate, collapsing to a fixed $5\times$\revthree{gradient‑modulation factor}\revthree{. Without Adam’s moment normalisation, this is effectively equivalent to using a global learning rate of $\eta = 5\times10^{-3}$, eliminating any plasticity‑driven adaptation.}
At $\beta = 1.0$, 24\% of steps receive only a $< 2\times$ \revthree{modulation factor}; given the layer~2
dead fractions observed ($\sim$6--13\%), this may be insufficient for rapid
integration of revived units.

\rev{\subsection{Effective-Rank Target $\rho^*$}

The rank target is set to $\rho^* = d_l/4$ (32 for 128-unit layers, 64 for 256-unit layers). Its role in Eq.~\ref{eq:deficit} is that of a \emph{normaliser} for the rank-deficit term, not a rank the layer is driven to attain: the deficit $(\rho^* - \rho^{(l)})/\rho^*$ is clipped at zero, so any layer whose effective rank exceeds $\rho^*$ simply contributes no rank deficit, and the controller responds only when rank falls below this conservative reference. Setting $\rho^*$ near the width $d_l$ would be unachievable in practice, the measurable effective rank is capped by $\min(B, d_l)$ for a diagnostic batch of size $B$, and entropy-based effective rank of realistic post-ReLU activations sits well below width, which would saturate the rank-deficit term and destroy its per-layer differentiation; a quarter of the width proved a serviceable reference across the 128- and 256-unit MLPs studied here. We have not performed a systematic sweep over $\rho^*$, nor verified that the fixed-fraction choice transfers to other architectures, input distributions, or very wide layers; both are acknowledged as open points, and treating $\rho^*$ (or the fraction $\rho^*/d_l$) as a tuned quantity with reported sensitivity is future work.}

\paragraph{Correction and genuine sensitivity sweep.} On closer inspection of the implementation, $\rho^*$ is in fact a single hardcoded constant (32) reused for every \texttt{SPM-Agent} instance regardless of network width, rather than computed per-network as $d_l/4$. For JBW's 128-unit layers, this constant equals $d_l/4$ as stated above; for Continual CartPole's 64-unit layers ($d_l=64$, see Table~\ref{tab:hparams_dqn}) it equals $d_l/2$, not $d_l/4$. The existing Continual CartPole results in Table~\ref{tab:cartpole} were therefore produced with $\rho^*=d_l/2$, and the paper's ``$\rho^*=d_l/4$'' framing did not previously reflect this. To give the genuine, non-heuristic sensitivity evidence this appendix previously lacked, we ran \spm{} on Continual CartPole with $\rho^*$ swept explicitly over $\{d_l/8, d_l/4, d_l/2\text{ (the value already used)}, 3d_l/4, d_l\} = \{8, 16, 32, 48, 64\}$, 3 seeds each, all other hyperparameters matching the main CartPole \spm{} configuration:

\begin{table}[h]
  \centering
  \small
  \begin{tabular}{lcc}
    \toprule
    $\rho^*$ & Fraction of $d_l=64$ & Overall mean reward \\
    \midrule
    8  & $d_l/8$ & $326.7 \pm 169.4$ \\
    16 & $d_l/4$ & $331.5 \pm 167.6$ \\
    32 & $d_l/2$ (used above) & $326.0 \pm 167.8$ \\
    48 & $3d_l/4$ & $332.6 \pm 169.5$ \\
    64 & $d_l$ & $330.4 \pm 171.2$ \\
    \bottomrule
  \end{tabular}
  \caption{\revfive{Continual CartPole overall mean reward (mean $\pm$ std across 3 seeds) as a function of the effective-rank target $\rho^*$, with all other hyperparameters fixed at the main-paper \spm{} configuration.}}
  \label{tab:rho_sweep}
\end{table}

Across the five fully completed settings ($\rho^*\!\in\!\{8,16,32,48,64\}$), overall mean reward remains essentially flat and statistically indistinguishable: all five means fall within a narrow 6--7 reward-unit band, well inside one standard deviation ($\approx$168--172) of every other configuration. A plausible mechanistic explanation is that the effective ranks actually observed during Continual CartPole training lie far below every tested $\rho^*$. Averaged over all diagnostic measurements in the main \spm{} run, layer-1 effective rank is $7.99\pm0.85$ (range $5.5$--$9.1$) and layer-2 is $7.73\pm1.35$ (range $4.4$--$9.3$), against a diagnostic-batch cap of $\min(B,d_l)$. Because the rank-deficit term $(\rho^*-\rho^{(l)})/\rho^*$ is normalised by $\rho^*$ itself, an observed rank this far below every tested reference value keeps the term near its clipped maximum regardless of which $\rho^*\!\in\!\{8,\dots,64\}$ is chosen, naturally producing the flat sweep observed here.

We emphasise that this explanation is plausible rather than proven: the completed sweep establishes that reward is insensitive to $\rho^*$ within the tested range on this benchmark, but does not by itself determine whether sensitivity would emerge in settings where the achievable effective rank approaches the target value. Nonetheless, within Continual CartPole, all tested $\rho^*$ values yield effectively identical performance, indicating that \spm{}'s behaviour is robust to the choice of rank target in this regime.

\subsection{Perturbation Threshold $\tau$}

The perturbation threshold $\tau = 0.10$ means targeted perturbation triggers when
$\geq 10\%$ of a layer's units are dead on the diagnostic batch.
Setting $\tau$ too low (e.g., 0.01) would trigger perturbation almost every
measurement step, effectively approaching global perturbation.
Setting $\tau$ too high (e.g., 0.30) would delay perturbation until catastrophic
collapse, when \revthree{gradient modulation} alone cannot compensate.
At our chosen $\tau = 0.10$, Layer~1 (mean dead fraction 1.7\%) rarely triggers
perturbation, while Layer~2 (6.5\%) triggers it selectively during high-dead periods.

\subsection{Measurement Interval $T_\text{measure}$}

A shorter measurement interval increases responsiveness at the cost of added compute.
With $T_\text{measure} = 200$ steps and a batch size of 64, each training step
corresponds to $\sim$1 episode (CartPole episodes are 150--200 steps on average).
Thus $T_\text{measure} = 200$ measures approximately once every 1--2 episodes, which is
frequent enough to detect post-switch degradation within 2--3 episodes, consistent
with the observed recovery speed.

\paragraph{Diagnostic Logging.}
During measurement steps, we record the realized relative update

\[
u_t^{(l)} = \frac{\|\theta_{t+1}^{(l)} - \theta_t^{(l)}\|_2}{\|\theta_t^{(l)}\|_2 + \epsilon},
\]

for analysis only. This logging is not part of the algorithm and does not
affect training dynamics.

\section{Full Per-Switch Recovery Breakdown}
\label{app:recovery}

\begin{table}[h]
  \centering
  
  \small
  \setlength{\tabcolsep}{6pt}
  \begin{tabular}{lcc}
    \toprule
    Agent & Mean recovery (ep) & Std \\
    \midrule
    \spm{} (ours)    & 3.9  & 11.9 \\
    DQN-FixedLR       & 6.5  & 17.7 \\
    L2-Reg            & 5.6  & 15.0 \\
    ShrinkAndPerturb  & 8.1  & 15.8 \\
    PeriodicReset     & 91.7$^*$ & 24.6 \\
    \midrule
    \spm{}-NoPerturb & \textbf{3.6} & 7.9 \\
    \spm{}-NoScale   & 2.5 & 7.2 \\
    \bottomrule
  \end{tabular}
\caption{%
    Mean recovery speed (episodes to reach reward $\geq 200$) per agent,
    averaged over all 9 task switches (10-seed mean $\pm$ std; cap 100 if not reached).
  }
  \label{tab:recovery_breakdown}
  \caption*{\footnotesize $^*$ Failed to reach reward $\geq 200$ within 100 episodes at most switches. Counted as 100.}
\end{table}

\spm{} recovers in 3.9 episodes on average across all 9 task switches, 40\% faster
than DQN (6.5 ep).
PeriodicReset rarely recovers within 100 episodes (mean 91.7 ep), confirming
that whole-network resets destroy the replay-buffer knowledge needed for fast
re-adaptation.

Table~\ref{tab:recovery_breakdown} shows that our full \spm{} method achieves the most reliable overall recovery performance across all nine task switches. Although the ablated variants (\rev{\spm{}-NoScale and \spm{}-NoPerturb}) report slightly lower mean recovery values, these numbers are misleading when viewed in isolation. Because failures are capped at 100 episodes, a method that collapses on difficult switches but recovers trivially on easy ones can obtain an artificially low mean. This effect is most evident in \rev{\spm{}-NoScale}, whose extremely small mean and variance indicate that it performs well only on the easiest switches while failing on the harder ones, consistent with the presence of challenging transitions, as reflected by the 91.7-episode failures of \textit{PeriodicReset}. In contrast, the full \spm{} method maintains consistently fast recovery while also handling the difficult switches robustly, resulting in a slightly higher mean but a more faithful reflection of true adaptability. These results demonstrate that both scaling and perturbation are necessary components, and that \spm{} (ours) provides the best and most stable recovery performance overall.

\rev{\section{Per-Seed Results and Statistical Comparisons}
\label{app:perseed}

All main experiments were completed for every scheduled seed: 10 seeds per agent on Continual CartPole, 5 on JBW, and 5 on CW10 (the additional CW10 revision variants in Table~\ref{tab:cw10_revision} use 3 runs each). Cross-seed standard deviations for all primary metrics are reported directly in Tables~\ref{tab:cartpole}--\ref{tab:cw10}. For completeness, Table~\ref{tab:cw10_perseed} lists the individual per-seed overall returns underlying Table~\ref{tab:cw10}.

\begin{table*}[t]
  \centering
  \small
  \setlength{\tabcolsep}{3pt}
  \begin{tabular}{lrrrrrr}
    \toprule
    Agent & s0 & s1 & s2 & s3 & s4 & Mean $\pm$ std \\
    \midrule
    \spm{} (ours)    & 309.7 & 688.0 & 692.8 & 671.3 & 556.6 & $583.7 \pm 163.0$ \\
    \spm{}-NoScale   & 360.4 & 535.3 & 727.3 & 546.7 & 607.0 & $555.3 \pm 133.0$ \\
    SAC-L2Reg         & 218.5 & 348.9 & 376.3 & 517.3 & 741.6 & $440.5 \pm 199.0$ \\
    SAC-FixedLR       & 429.3 & 607.8 & 327.1 & 477.6 & 314.1 & $431.2 \pm 120.3$ \\
    \spm{}-NoPerturb & 417.8 & 356.5 & 231.3 & 352.9 & 313.8 & $334.5 \pm 68.7$ \\
    \bottomrule
  \end{tabular}
  \caption{CW10 per-seed overall mean episode reward (2\,000 episodes per
  seed). Every agent completed all 5 seeds.}
  \label{tab:cw10_perseed}
\end{table*}

\paragraph{Significance analysis.}
Welch's two-sided $t$-tests on the per-seed overall returns give:
\spm{} vs.\ \spm{}-NoPerturb $t = 3.15$, $p = 0.023$;
\spm{} vs.\ SAC-FixedLR $t = 1.68$, $p = 0.135$;
\spm{} vs.\ SAC-L2Reg $t = 1.24$, $p = 0.251$;
\spm{} vs.\ \spm{}-NoScale $t = 0.30$, $p = 0.772$.
Pooling the three replicate runs of Table~\ref{tab:cw10_revision} with the
five main seeds (8 independent runs, $573.6 \pm 135.6$) yields \spm{} vs.\
SAC-FixedLR $t = 1.98$, $p = 0.078$. On CartPole (10 seeds), \spm{} vs.\
DQN-FixedLR gives $t = 1.44$, $p = 0.170$, and \spm{} vs.\ \spm{}-NoScale
$p = 1.00$. We state the resulting picture plainly: at the available seed
counts, only the perturbation ablation (\spm{} vs.\ \spm{}-NoPerturb) is
statistically significant at $\alpha = 0.05$; the advantages over the fixed-LR
and $L_2$ baselines are consistent in sign across benchmarks and seeds but not
individually significant, and the \revthree{gradient-modulation} ablation is within noise. Claims
in the main text are scoped accordingly. Per-seed JBW Layer-2 dead fractions
show the same separation as the means with no overlap between \spm{}
(0.053--0.062 across seeds) and DQN-FixedLR (0.364--0.640).}

\rev{\section{Task-Switch Signals and the Reward-Drop Detector}
\label{app:detector}

Table~\ref{tab:switch_signals} summarises, for every benchmark, exactly what
signal triggers the proactive hook of two-timescale plasticity maintenance.

\begin{table*}[h]
  \centering
  \small
  \setlength{\tabcolsep}{3pt}
  \begin{tabular}{lll}
    \toprule
    Benchmark & Switch signal & Notes \\
    \midrule
    CartPole   & 200-ep schedule & Boundary oracle \\
    JBW        & None            & Hook disabled; reactive only \\
    CW10       & 200-ep schedule & Boundary oracle \\
    CW10 (ReactiveOnly) & None              & Proactive pathway disabled \\
    CW10 (AutoOracle) & Reward-drop detector & No privileged signal \\
    ManiSkill3 & 100-ep schedule & Boundary oracle (preliminary) \\
    \bottomrule
  \end{tabular}
  \caption{Task-switch signal per benchmark. The signal is consumed only by
  \spm{}'s proactive hook; no baseline uses it.}
  \label{tab:switch_signals}
\end{table*}

\begin{algorithm}[h]
\caption{Reward-drop task-switch detector (AutoOracle)}
\label{alg:autooracle}
\small
\begin{algorithmic}[1]
\REQUIRE short window $W_s = 10$, long window $W_l = 30$,
         drop ratio $\kappa = 0.5$, cooldown $C = 100$ episodes
\STATE $H \leftarrow [\,]$ (episode-reward history); $c \leftarrow 0$
\FOR{each finished episode with reward $r$}
  \STATE append $r$ to $H$
  \IF{$c > 0$} \STATE $c \leftarrow c - 1$; \textbf{continue} \ENDIF
  \IF{$|H| < W_s + W_l$} \STATE \textbf{continue} \ENDIF
  \STATE $\mu_s \leftarrow$ mean of last $W_s$ entries of $H$
  \STATE $\mu_l \leftarrow$ mean of the $W_l$ entries preceding them
  \IF{$\mu_l > 10^{-3}$ \AND $\mu_s < \kappa\,\mu_l$}
    \STATE trigger proactive response (Eqs.~\ref{eq:perturb}, \ref{eq:floor})
    \STATE $c \leftarrow C$; \quad $H \leftarrow [\,]$
  \ENDIF
\ENDFOR
\end{algorithmic}
\end{algorithm}

The detector uses only the agent's own episode-reward stream. The guard
$\mu_l > 10^{-3}$ prevents spurious triggers when the recent baseline is
near zero, which also means drops from a near-zero or negative reward level
go undetected---a known limitation in reward-sparse regimes. After each
trigger, the history is cleared and detection pauses for $C$ episodes, so at
most one intervention fires per detected drop. Detection latency is on the
order of the short window ($\sim$10 episodes), compared to the immediate
response of the schedule oracle; Table~\ref{tab:cw10_revision} quantifies the
resulting performance difference on CW10.}

\revtwo{\section{Robustness Evaluation}
\label{app:revision2}

This section reports four additional robustness checks, run on the same CW10 protocol as Table~\ref{tab:cw10} (200 episodes/task,
10 tasks, batch size 2048).

\paragraph{NTK-rank vs.\ activation-rank (2 seeds each: \spm{}, SAC-FixedLR,
CBP-SAC, instrumented to log both metrics every measurement step).}
Figure~\ref{fig:revision2_w4} and Table~\ref{tab:revision2_w4} correlate the
paper's activation-based effective rank $\rho$ (mean over the four critic
layers) against an empirical NTK effective rank computed from a small sampled
batch, pooling all measurement steps within each agent.

\begin{table}[h]
  \centering
  \small
  \begin{tabular}{lcc}
    \toprule
    Agent & Pearson $r$ & $p$ \\
    \midrule
    \spm{} (ours)  & $0.87$ & ${<}10^{-3}$ \\
    SAC-FixedLR     & $0.62$ & ${<}10^{-3}$ \\
    CBP-SAC         & $0.10$ & ${<}10^{-3}$ \\
    Pooled (all three, $n{=}11970$) & $0.68$ & ${<}10^{-3}$ \\
    \bottomrule
  \end{tabular}
    \caption{Pearson correlation between activation-rank $\rho$ and empirical
  NTK-rank, pooled over all measurement steps (2 seeds/agent, $n{=}3990$
  steps/agent unless noted).}
  \label{tab:revision2_w4}
\end{table}

\begin{figure}[h]
  \centering
  \includegraphics[width=\linewidth]{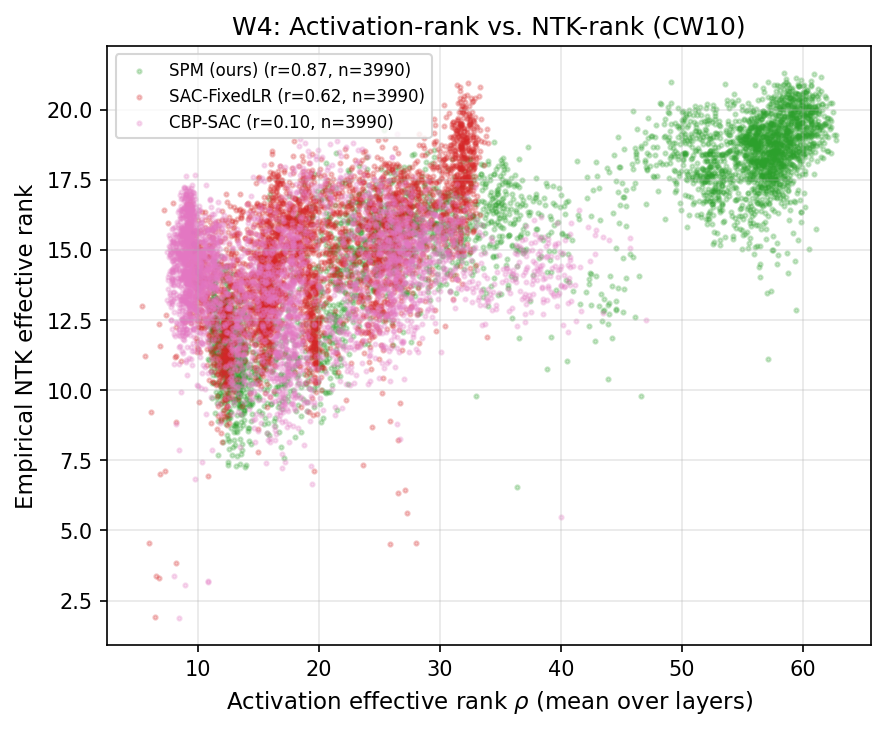}
  \caption{Activation effective rank vs.\ empirical NTK effective rank, CW10,
  2 seeds/agent. \label{fig:revision2_w4}}
\end{figure}

The activation-based proxy tracks the NTK-based functional rank well under
\spm{}'s own training dynamics ($r=0.87$) and moderately under fixed-LR SAC
($r=0.62$), supporting its use as a cheap online diagnostic. The correlation
is much weaker under CBP-SAC ($r=0.10$): CBP's abrupt, scheduled unit
reinitialisation likely decouples the two rank measures in a way that
\spm{}'s continuous perturbation does not, so the proxy should not be assumed
to transfer to reset-based plasticity methods without separate validation.

\paragraph{\revthree{Does Adam absorb the intended per-layer gradient modulation? (preliminary, absolute-norm, pooled-seed analysis; 2 seeds, \spm{} only, since $s^{(l)}$ is defined only for \spm{}).}}
Plasticity deficit already flags, as a caveat, that Adam's per-parameter
second-moment normalisation may absorb much of the effect of the scalar
multiplier $s^{(l)}$ on the realised weight update. We test this directly by
logging the realised per-layer update magnitude $\|\Delta W_l\|$ at every
measurement interval and correlating it against the intended $s^{(l)}$ used
for that interval (Figure~\ref{fig:revision2_w5}).

\begin{figure}[h]
  \centering
  \includegraphics[width=\linewidth]{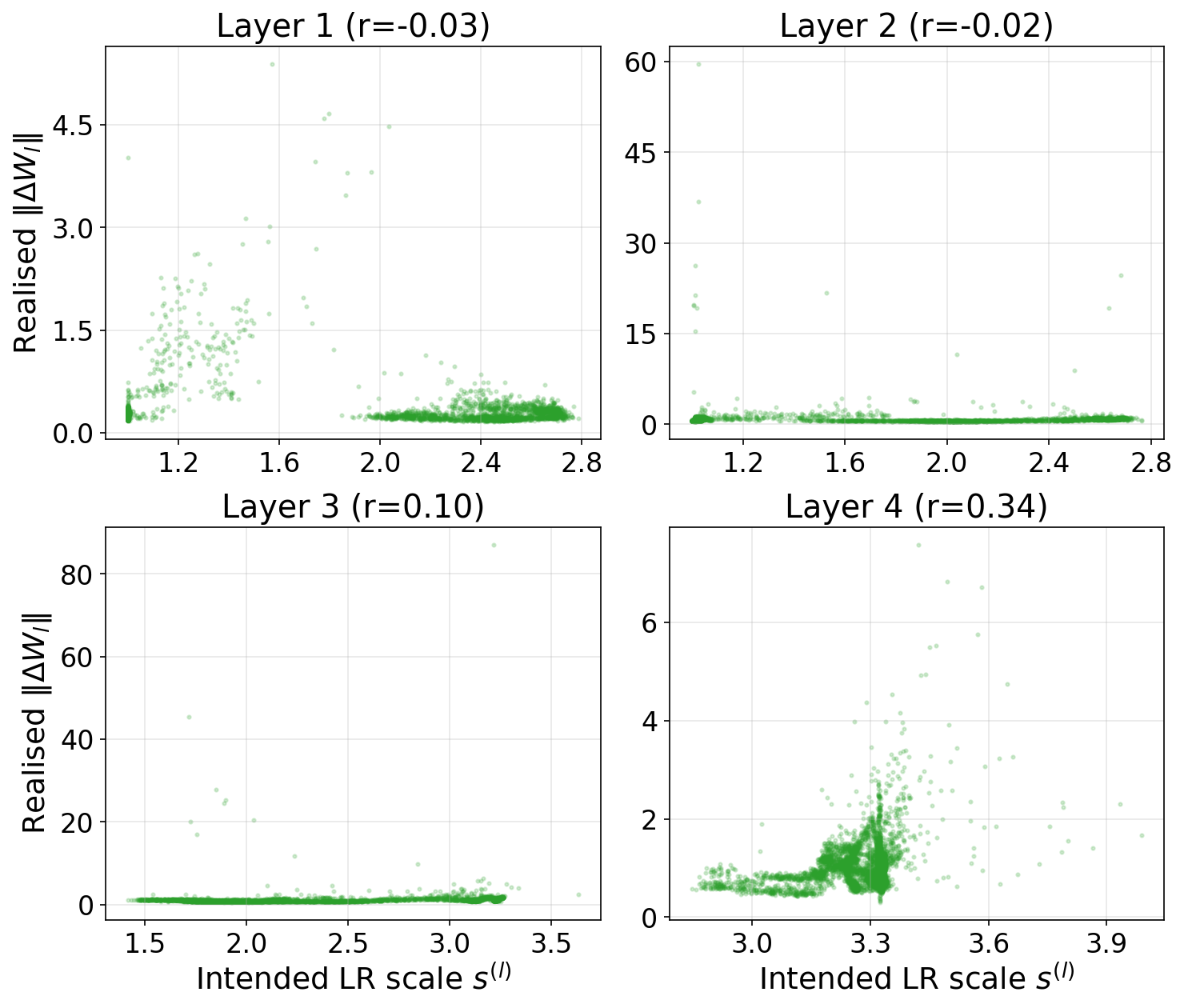}
  \caption{Intended \revthree{gradient-modulation factor} $s^{(l)}$ vs.\ realised Adam update norm
  $\|\Delta W_l\|$, per critic layer, CW10, 2 seeds.
  \label{fig:revision2_w5}}
\end{figure}

Per-layer Pearson correlations are $r=-0.03$ (L1), $r=-0.02$ (L2), $r=0.10$
(L3), $r=0.35$ (L4) ($n{=}3988$ each, pooling both seeds into a single
correlation). The two largest hidden layers show
no meaningful relationship between the intended \revthree{modulation factor} and the realised
update magnitude, and only the last layer shows a moderate positive
relationship. This is consistent with, and further reinforces, the paper’s existing caveat:
the \revthree{gradient-modulation} pathway likely contributes less, and in a less
mechanistically direct manner, than the targeted-perturbation pathway, matching the ablation results in
Table~\ref{tab:cw10} where \spm{}-NoScale (perturbation only) nearly matches
full \spm{}. \revthree{This analysis uses the \emph{absolute} update norm and pools both
seeds into one correlation, which conflates within-seed and between-seed
variation; Appendix reports a methodologically
stricter follow-up (relative update magnitude, per-seed Spearman correlation
computed independently and then aggregated across seeds) using the new
realized-update logging introduced for this analysis.}

\paragraph{Retention / backward transfer (2 seeds each: \spm{}, SAC-FixedLR,
CBP-SAC, instrumented with a full 10-task retention evaluation after every
task block).}
Figure~\ref{fig:revision2_w7} shows the resulting $10\times10$ retention
matrices (reward on task $i$, evaluated after training through task $j \geq
i$). Table~\ref{tab:revision2_w7} summarises backward transfer, defined per
task $i<10$ as (reward on $i$ after the full curriculum) $-$ (reward on $i$
immediately after training it).

\begin{figure}[h]
  \centering
  \includegraphics[width=\linewidth]{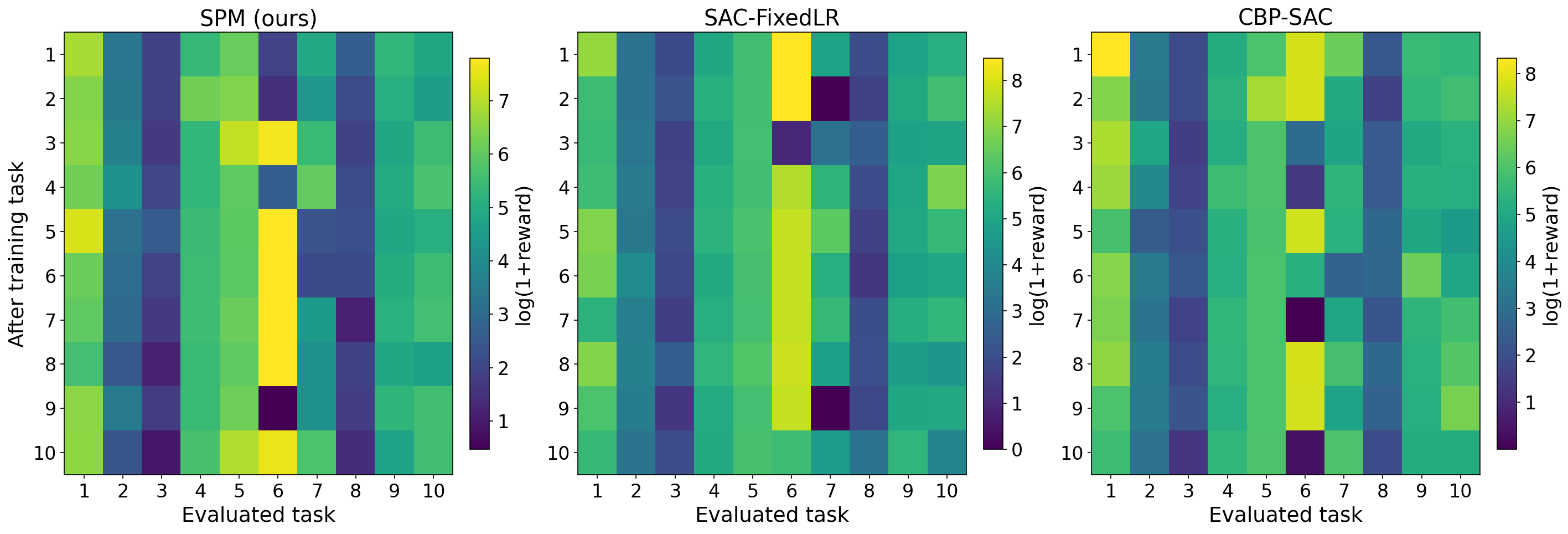}
  \caption{Retention matrices (log-scaled reward), CW10, 2 seeds/agent.
  \label{fig:revision2_w7}}
\end{figure}

\begin{table}[h]
  \centering
  \small
  \begin{tabular}{lcc}
    \toprule
    Agent & Mean BT & Median BT \\
    \midrule
    \spm{} (ours)  & $+18.7$  & $-2.9$  \\
    SAC-FixedLR     & $-341.0$ & $-11.2$ \\
    CBP-SAC         & $-426.1$ & $-9.2$  \\
    \bottomrule
  \end{tabular}
  \caption{Backward transfer (tasks 1--9), CW10, 2 seeds/agent.}
  \label{tab:revision2_w7}
\end{table}

We report both statistics because they tell different parts of the story:
the \emph{mean} backward transfer favours \spm{} by a wide margin, but this
is driven largely by one or two individual tasks with very high reward
variance (in particular task 1, where the fixed-LR and CBP baselines both
show a large late-training drop). The \emph{median} backward transfer, more robust to those outlier tasks, shows all three agents forgetting only modestly (\spm{} $-2.9$, CBP-SAC $-9.2$, SAC-FixedLR $-11.2$), with \spm{} consistently smallest but the gap far less dramatic than the mean alone suggests. We present this transparently rather than lead with the more favourable mean-only figure.

\paragraph{Updated 5-seed CBP-SAC / ReDo-SAC baselines (2 additional seeds
each, on top of the 3 already in Table~\ref{tab:cw10_revision}).}
Table~\ref{tab:revision2_w9} supersedes the corresponding rows of
Table~\ref{tab:cw10_revision} with the full 5-seed estimate.

\begin{table}[h]
  \centering
  \small
  \begin{tabular}{lccc}
    \toprule
    Agent & Overall $\uparrow$ & Early (T1--5) $\uparrow$ & Late (T6--10) $\uparrow$ \\
    \midrule
    CBP-SAC  & $533.8 \pm 181.8$ & $604.2$ & $463.5$ \\
    ReDo-SAC & $390.0 \pm 36.2$  & $473.0$ & $307.1$ \\
    \bottomrule
  \end{tabular}
  \caption{CBP-SAC / ReDo-SAC at 5 seeds (protocol identical to
  Table~\ref{tab:cw10_revision}).}
  \label{tab:revision2_w9}
\end{table}

The CBP-SAC's cross-seed standard deviation
($104.4\rightarrow181.8$) and raised its overall mean somewhat ($487.9
\rightarrow 533.8$), reflecting one high-performing seed (overall $820.2$);
ReDo-SAC is essentially unchanged ($386.3\rightarrow390.0$). Both remain
below full \spm{} ($583.7$)}


Plasticity deficit multiplies the gradient of layer $l$ by $s^{(l)}$ \emph{before}
the Adam update ($g_t^{(l)} \leftarrow s_t^{(l)} g_t^{(l)}$); because Adam
normalises by a running estimate of the second moment, this rescaling of the
optimizer's \emph{input} need not translate into a proportional change in the
realised parameter-space step. Appendix~\ref{app:revision2}'s preliminary
analysis (absolute update norm, pooled across two seeds into a single
correlation) found only a weak, layer-dependent relationship. Here we repeat
the analysis with a methodology designed to avoid that pooling: we log, at
every measurement step and separately for each online critic (critic1 and
critic2, which share the same $s^{(l)}$ but accumulate distinct weight
histories and are therefore \emph{not} merged), the relative parameter
displacement
\[
u_t^{(l)} = \frac{\bigl\|\theta_{t+1}^{(l)} - \theta_t^{(l)}\bigr\|_2}
                  {\bigl\|\theta_t^{(l)}\bigr\|_2 + \epsilon}, \qquad
\epsilon = 10^{-12},
\]
measured immediately before and after the single \texttt{optimizer.step()}
call that consumes $s_t^{(l)}$, alongside $s_t^{(l)}$, the plasticity deficit
$\phi_t^{(l)}$, the dead-neuron fraction $\delta_t^{(l)}$, and the effective
rank $\rho_t^{(l)}$ for that layer and step. Target-network parameters are
excluded, since they are not gradient-modulated (they are updated only via
the Polyak average.).

\paragraph{Methodology.} For each seed independently, we compute the Spearman
rank correlation (primary statistic, robust to the non-linear saturation of
$s^{(l)}$ at $s_\text{max}$) and the Pearson correlation (secondary) between
$s_t^{(l)}$ and $u_t^{(l)}$, per layer and per critic. We then report the
mean $\pm$ std of these per-seed correlations \emph{across} seeds, rather than
pooling all (seed, step) pairs into one correlation, since measurement steps
within a seed are not independent draws. We additionally report per-layer,
per-critic mean $\pm$ std of $s^{(l)}$ and $u^{(l)}$ themselves, and, as a
secondary check, the correlation between $\phi^{(l)}$ and $u^{(l)}$. A
lagged variant (correlating $s_t^{(l)}$ with $u_{t+1}^{(l)}$, the update at
the \emph{next} measurement interval) is reported where informative, to
probe whether an elevated modulation factor has a delayed rather than
immediate effect on the realised update.

\section{Continual CartPole Phase Analysis}
\label{app:cartpole_phase}
We construct a set of Continual CartPole tasks by adapting the standard CartPole environment and systematically customizing its dynamics parameters, as summarized in Table~\ref{tab:continual_cartpole_tasks}. This curriculum introduces controlled variations in gravity, pole mass, and pole length, producing a sequence of distinct yet related regimes that repeatedly challenge the agent’s ability to retain and restore plasticity across task switches.

\begin{table}[t]
\centering
\begin{tabular}{lccc}
\toprule
\textbf{Task} & \textbf{Gravity} & \textbf{Pole Mass} & \textbf{Pole Length} \\
\midrule
Default        & 9.8  & 0.10 & 0.50 \\
Heavy-Slow     & 14.0 & 0.20 & 0.70 \\
Light-Fast     & 7.0  & 0.05 & 0.30 \\
Default-Heavy  & 9.8  & 0.15 & 0.60 \\
\bottomrule
\end{tabular}
\caption{Dynamics parameters for the four-task Continual CartPole curriculum. 
Tasks switch every 200 episodes and repeat indefinitely in this order.}
\label{tab:continual_cartpole_tasks}
\end{table}

\begin{table*}[h]
  \centering
  \small
  \setlength{\tabcolsep}{1.5pt}
  \begin{tabular}{lrrrrrr}
    \toprule
    Agent & Ph.1 & Ph.2 & Ph.5 & Ph.6 & Ph.9 & Ph.10 \\
          & (Default) & (H-Slow) & (Default) & (H-Slow) & (Default) & (H-Slow) \\
    \midrule
    \spm{} (ours)   & 168.3 & 331.7 & 360.2 & \textbf{353.3} & \textbf{374.9} & \textbf{362.0} \\
    DQN-FixedLR      & 155.0 & \textbf{339.5} & 354.8 & 325.8 & 334.5 & 285.6 \\
    L2-Reg           & 155.2 & 300.0 & 331.7 & 353.8 & 338.3 & 318.3 \\
    ShrinkAndPerturb & 149.9 & 137.2 & 182.8 & 188.8 & 192.8 & 171.9 \\
    PeriodicReset    & \textbf{168.6} & 23.5 & 15.6 & 12.9 & 40.1 & 33.7 \\
    \bottomrule
  \end{tabular}
  \caption{Mean reward per selected CartPole phase (10-seed mean). Phases repeat
           with period 4. \spm{} sustains and improves on repeated dynamics; DQN degrades.}
  \label{tab:cartpole_phase}
\end{table*}
Table~\ref{tab:cartpole_phase} highlights how performance evolves as the four CartPole dynamics repeat across the 10-phase curriculum. While all agents experience shifts in reward as the environment changes, \spm{} uniquely demonstrates sustained and improving performance when previously encountered dynamics reappear (Phases 5--6 and 9--10). In contrast, DQN-FixedLR and L2-Reg show partial retention but gradual degradation, and both ShrinkAndPerturb and PeriodicReset suffer severe collapse on repeated phases. These trends indicate that \spm{} not only adapts quickly to new dynamics but also preserves and reuses knowledge across cycles, reflecting robust long-horizon plasticity rather than short-term memorisation.

\begin{figure*}[h]
  \centering
  \includegraphics[width=\linewidth]{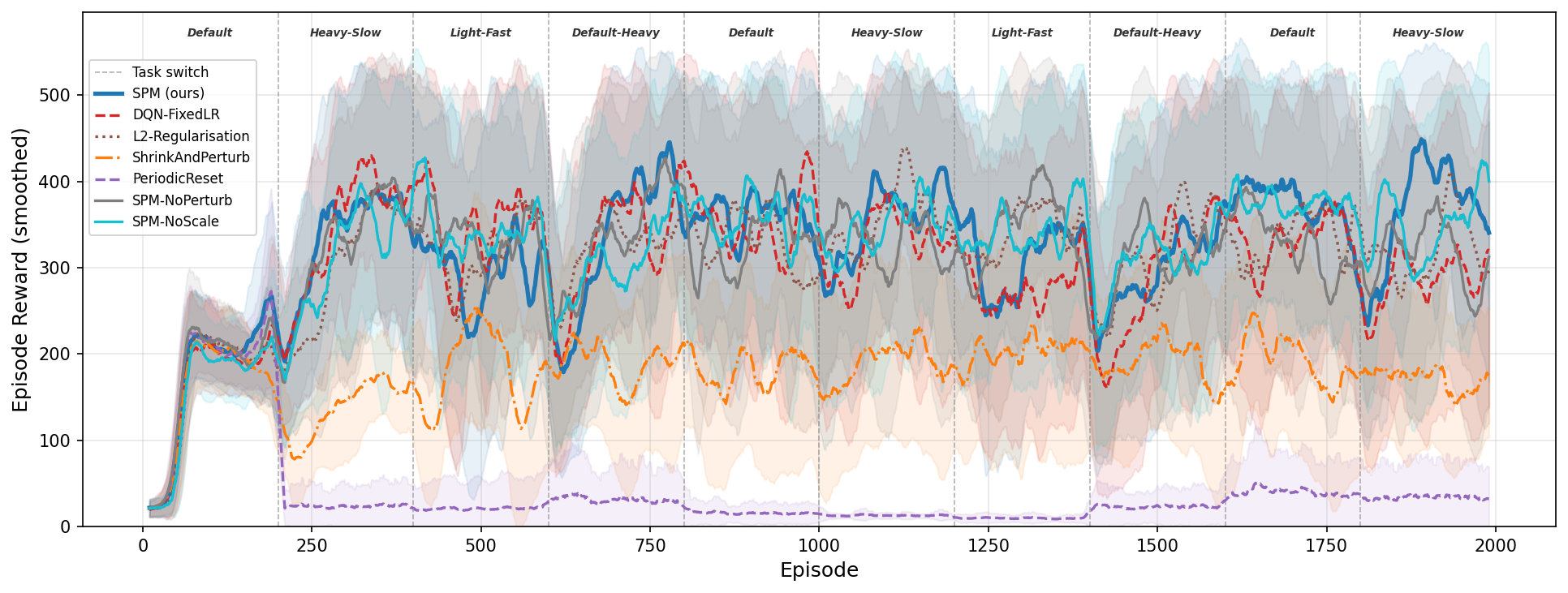}
  \caption{%
    {Continual CartPole learning curves (smoothed, all agents, 10 seeds).}
    Vertical dashed lines mark task switches; phase names shown at top.
    \spm{} (blue) shows sustained and improving reward in Phases 5--10 while
    DQN-FixedLR degrades on repeated dynamics.
    PeriodicReset (purple) collapses near zero throughout.
  }
\end{figure*}
The figure shows smoothed learning curves across ten seeds for all agents on the continual CartPole benchmark. Vertical dashed lines indicate task switches. \spm{} maintains high returns and improves steadily across repeated phases, whereas DQN-FixedLR exhibits degradation when earlier dynamics reappear. Regularization-based baselines recover only partially, and PeriodicReset collapses near zero throughout.

\section{Plasticity Metrics: Formal Properties}
\label{app:theory}

\subsection{Effective Rank as NTK Proxy}

Let $\Theta(\mathbf{x}, \mathbf{x}') = \nabla_\theta f(\mathbf{x})^\top
\nabla_\theta f(\mathbf{x}')$ denote the NTK at inputs $\mathbf{x}, \mathbf{x}'$.
\citep{he2025spectral} show that the eigenspectrum of the NTK Gram matrix
$K_{ij} = \Theta(\mathbf{x}_i, \mathbf{x}_j)$ collapses during training, reducing
the effective rank of $\mathbf{K}$.
For a two-layer ReLU network with weight matrix $\mathbf{W}^{(2)} \in
\mathbb{R}^{d_\text{out} \times d_1}$:
\begin{equation}
  \nabla_{\mathbf{W}^{(2)}} f(\mathbf{x})
    = \mathbf{D}^{(1)}(\mathbf{x})\, \mathbf{x},
  \label{eq:ntk_grad}
\end{equation}
where $\mathbf{D}^{(1)}(\mathbf{x}) = \operatorname{diag}(\mathbf{1}[a^{(1)}(\mathbf{x}) > 0])$
is the ReLU indicator matrix.
When unit $j$ is dead, its row in $\mathbf{D}^{(1)}(\mathbf{x})$ is zero for all
$\mathbf{x}$, directly removing one column from the gradient matrix and reducing
the NTK Gram matrix rank.
Equation~\eqref{eq:dead} directly counts these lost columns, while
equation~\eqref{eq:erank} measures the resulting rank collapse.
\spm{}'s targeted perturbation~\eqref{eq:perturb} revives the indicator, restoring
the lost gradient direction.

\subsection{\rev{The Plasticity Deficit as a Proportional-Control Heuristic}}

Consider a meta-objective $\mathcal{M}(\{s^{(l)}\}) = \mathbb{E}[\rho^{(l)}]$
that maximises the expected effective rank by choosing per-layer \revthree{gradient-modulation factors}.
A first-order meta-gradient update would be:
\begin{equation}
  s^{(l)} \leftarrow s^{(l)} + \alpha_\text{meta} \cdot
    \nabla_{s^{(l)}} \mathcal{M}.
  \label{eq:meta_update}
\end{equation}
Computing $\nabla_{s^{(l)}} \mathcal{M}$ requires differentiating through the
inner training loop (bi-level optimisation).
\rev{\spm{} does \emph{not} attempt to estimate this derivative. Instead, it uses the measured deficit as the error signal of a proportional controller, motivated by the following qualitative observations:}
\begin{itemize}
  \item A layer with high dead fraction has low effective rank
        ($\rho^{(l)} \ll \rho^*$), so it needs a larger \revthree{gradient-modulation factor}.
  \item The rank deficit $(\rho^* - \rho^{(l)}) / \rho^*$ is \rev{used as a monotone proxy for} the
        magnitude of the required correction.
  \item The closed-form rule \rev{of Eq.~\ref{eq:scale}} implements a
        one-step proportional controller with gain \rev{$(s_\text{max}-1)/(1+\beta_\rho)$}.
\end{itemize}
\rev{We emphasise the limits of this analogy. The deficit $\phi^{(l)}$ is not an estimator of $\nabla_{s^{(l)}} \mathcal{M}$: that derivative would have to account for the dependence of $\rho^{(l)}$ on $s^{(l)}$ through the parameter update and the optimizer state, which \spm{} never computes, and we make no exactness claim even for linear models. Furthermore, since \spm{} rescales raw gradients \emph{before} Adam, the correspondence between $s^{(l)}$ and the realised parameter step is only approximate: Adam's second-moment estimate $\hat{v}$ itself grows with the rescaled gradients, so a persistent scale is partially cancelled by the $1/\sqrt{\hat{v}}$ normalisation, and the optimizer state depends on the history of applied scales. Transient scale increases (such as the task-switch floor, which acts before $\hat{v}$ adapts) therefore have a larger effective impact than persistent ones. Eqs.~\ref{eq:deficit}--\ref{eq:scale} should accordingly be understood as a proportional-control heuristic that increases the update magnitude of plasticity-deficient layers, with the meta-objective $\mathcal{M}$ serving only to motivate the controller's sign and monotonicity. An empirical comparison against true step-size meta-learning (e.g., IDBD-style updates \citep{javed2024idbd}) or a direct optimizer-level baseline is left to future work.}

\section{Computing Infrastructure}

All experiments were conducted on a workstation running Ubuntu 24.04 LTS. The software environment consisted of Python 3.10 and PyTorch 2.4.0. The workstation was equipped with an NVIDIA RTX A6000 GPU (48\,GB VRAM), an Intel Xeon CPU, and 512\,GB RAM. All reported experiments were performed under this hardware and software configuration.

\section{Discussion}
Across all three benchmarks, the results demonstrate that maintaining plasticity enables, rather than constrains, peak performance. \spm{} consistently achieves both the highest returns and the lowest dead-neuron fractions, challenging the common assumption that plasticity-restoring interventions necessarily trade off with asymptotic performance. Networks that preserve representational diversity continue to refine their policies even as rewards increase, whereas networks suffering from plasticity degradation exhibit premature plateaus.
SPM establishes a feedback loop for plasticity maintenance: representation degradation is continuously diagnosed, followed by localized intervention that restores learning capacity before catastrophic collapse occurs.

A key design principle emerging from these findings is that the granularity of intervention should match the granularity of failure. Plasticity collapse occurs at the level of individual neurons, not entire layers. Consequently, global resets or indiscriminate noise injections either erase accumulated knowledge or repeatedly perturb healthy units. In contrast, \spm{} employs a targeted, neuron-level reinitialization strategy that restores plasticity while preserving functional representations, achieving a balance that global methods cannot.

The approach also exhibits strong scalability across architectures and algorithms. Although initially developed for DQN with a two-layer MLP and discrete actions, \spm{} transfers directly to SAC with a deeper critic network and continuous control, without modification to the underlying mechanism. The diagnostics that drive the method, dead-neuron fraction and activation effective rank, are inherently architecture-agnostic; only the specific network used for measurement changes across instantiations.

\end{document}